\documentclass{article}
\usepackage{microtype,graphicx,booktabs,hyperref}
\usepackage[preprint]{icml2027}
\usepackage{amsmath,amssymb,amsthm,tikz,colortbl}
\definecolor{ink}{HTML}{125C72}
\definecolor{wash}{HTML}{E4F2F3}
\definecolor{slate}{HTML}{344754}
\definecolor{rulegrey}{HTML}{92A9B2}
\newtheorem{proposition}{Proposition}
\newcommand{\ip}[2]{\langle #1,#2\rangle}
\newcommand{\R}{\mathbb R}
\newcommand{\E}{\mathbb E}

\hypersetup{
    pdfsubject={Research preprint on talking face generation}
}

\newcommand{\mail}[1]{%
    {\scriptsize\href{mailto:#1}{\nolinkurl{#1}}}
}
\icmltitlerunning{Does Everyone Smile the Same? Measuring Speaker--Emotion Interactions}
\begin{document}

\twocolumn[
\icmltitle{Does Everyone Smile the Same?
Measuring Speaker--Emotion Interactions
in Talking Face Generation}

\icmlsetsymbol{sep}{,}

\begin{icmlauthorlist}
\setlength{\tabcolsep}{0pt}

\begin{tabular*}{.98\linewidth}
{@{\extracolsep{\fill}}cccc@{}}

\icmlauthor{Hao Yang}{hit,sep,qd} &
\icmlauthor{Wei Zheng}{hit} &
\icmlauthor{Kailei Chen}{hit} &
\icmlauthor{Qun Wang}{hit}\\

\mail{hyang@ir.hit.edu.cn} &
\mail{wzheng128@163.com} &
\mail{26s130413@stu.hit.edu.cn} &
\mail{26S130410@stu.hit.edu.cn}\\

\noalign{\vskip 4pt}

\icmlauthor{Dianhui Chu}{hit} &
\icmlauthor{Zhiying Tu}{hit} &
\icmlauthor{Yanyan Zhao}{hit} &
\icmlauthor{Bing Qin}{hit}\\

\mail{chudh@hit.edu.cn} &
\mail{tzy_hit@hit.edu.cn} &
\mail{yyzhao@ir.hit.edu.cn} &
\mail{qbing@ir.hit.edu.cn}

\end{tabular*}
\end{icmlauthorlist}

\icmlaffiliation{hit}{
Harbin Institute of Technology, China}

\icmlaffiliation{qd}{
Qingdao Innovation and Development Base,
Harbin Institute of Technology, Qingdao, China}

\icmlcorrespondingauthor{Hao Yang}{hyang@ir.hit.edu.cn}

\icmlkeywords{talking face generation, personalization, evaluation, facial motion}
\vskip 0.1in
]
\printAffiliationsAndNotice{}
\begin{abstract}
A talking face generator can reproduce the distribution of smiles while assigning the broadest smiles to the wrong people. We introduce Speaker--Emotion Profile Alignment (SEPA), a slope measuring how strongly a speaker's characteristic deviations in facial movement across emotions recur in new utterances. We decompose the slope into relative magnitude and directional correspondence. Across seven model families and 4,416 benchmark videos, all six configurations tested on both MEAD and CREMA-D fall below held-out recordings on both datasets. In a controlled comparison with 40 CREMA-D speakers, assigning PC-Talk expression strengths to their intended speakers improves SEPA by 0.028 over permuting the same strengths (95\% paired interval 0.004--0.058). Raising strength uniformly also improves SEPA over the default. The two interventions yield similar directional estimates despite different amounts of repeatable variation. Distinguishing these effects requires controlling who receives each command.

\end{abstract}

\section{Introduction}
Some people smile broadly but barely move their brows in surprise. Others show the reverse pattern. Viewers can use facial motion to recognize familiar people \citep{lander,girges}. When a talking face generator animates a portrait to new speech, how much of that person's characteristic movement survives? We use emotion labels to describe instructed expressions and make no inference about subjective feelings \citep{barrett}.

\begin{figure*}[t]
\centering
\begingroup
\definecolor{tealA}{HTML}{135E76}
\definecolor{rustA}{HTML}{9A4020}
\definecolor{darkA}{HTML}{182E42}
\color{darkA}
\begin{minipage}[t]{.465\linewidth}
\centering\small\textbf{(a) Measure the range of lip-corner motion}\\[3pt]
\begingroup
\definecolor{rec}{HTML}{135E76}
\definecolor{gen}{HTML}{9A4020}
\setlength{\tabcolsep}{.004\linewidth}
\renewcommand{\arraystretch}{1.04}
\small
\begin{tabular}{@{}cc@{\hspace{.028\linewidth}}cc@{}}
\multicolumn{2}{c}{\color{rec}\textbf{MEAD recording}}&\multicolumn{2}{c}{\color{gen}\textbf{Xemo-Talker}}\\
\cmidrule(r){1-2}\cmidrule(l){3-4}
\scriptsize Low AU12 & \scriptsize High AU12 & \scriptsize Low AU12 & \scriptsize High AU12\\[1pt]
\includegraphics[width=.236\linewidth]{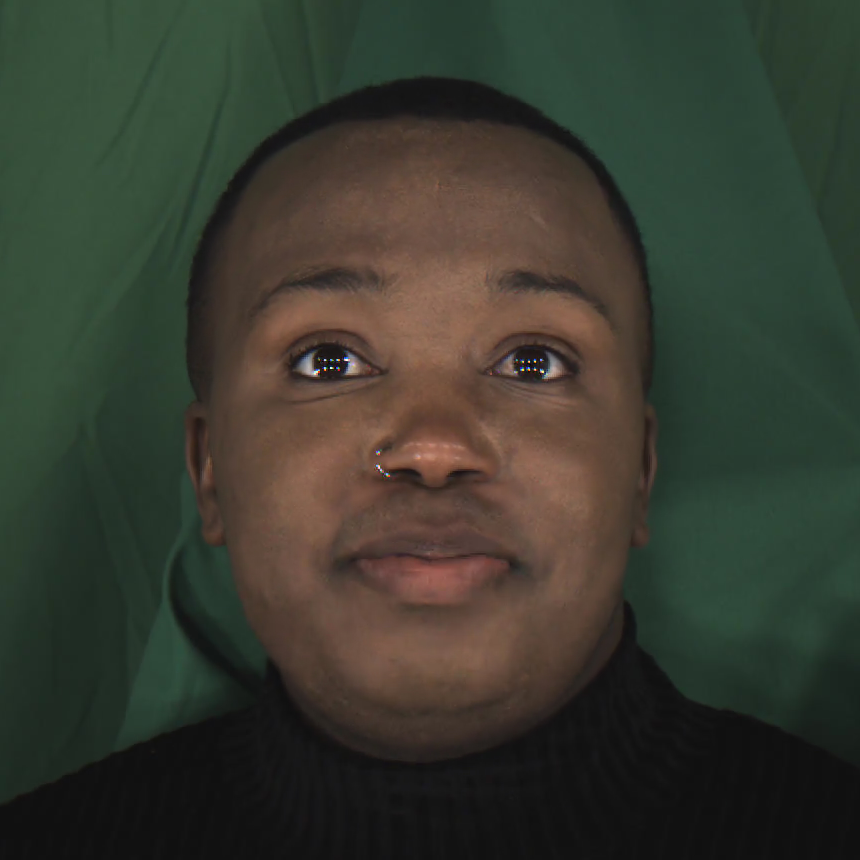}&\includegraphics[width=.236\linewidth]{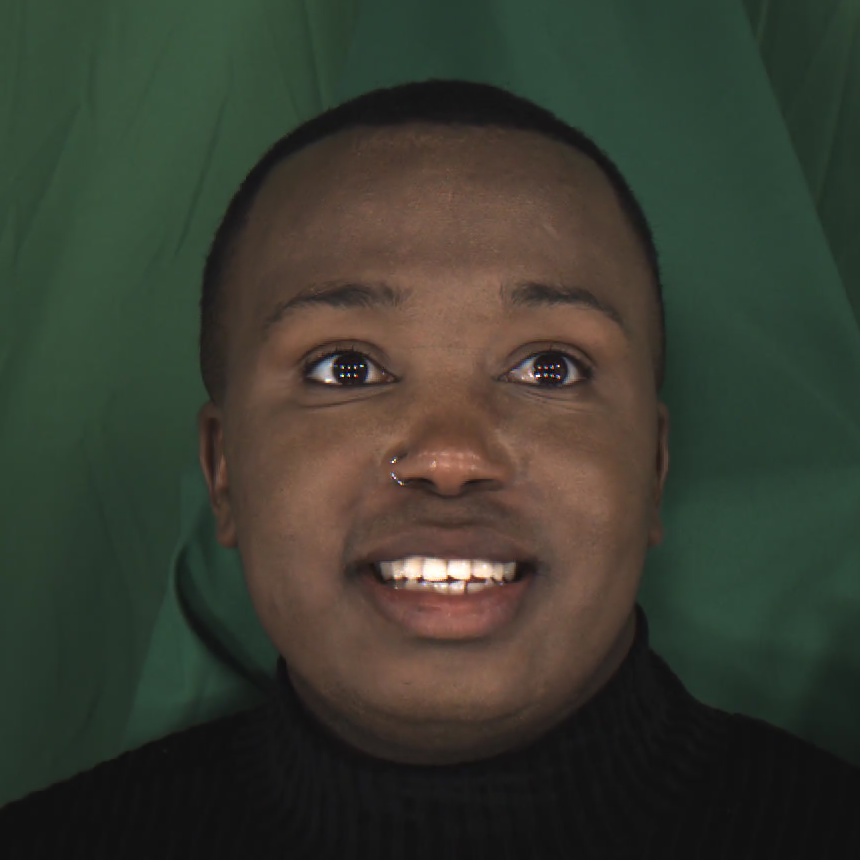}&\includegraphics[width=.236\linewidth]{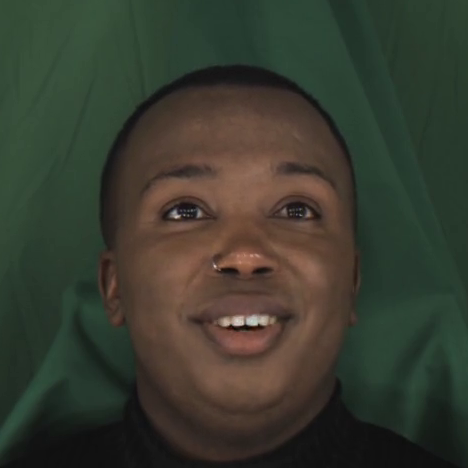}&\includegraphics[width=.236\linewidth]{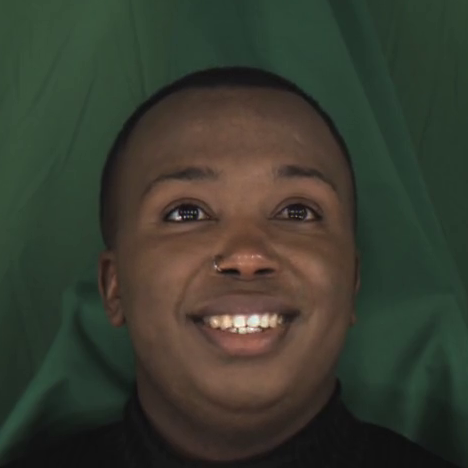}\\
\multicolumn{2}{c}{\footnotesize M007\enspace $\Delta_{12}=0.74$}&\multicolumn{2}{c}{\footnotesize M007\enspace $\Delta_{12}=0.98$}\\[4pt]
\includegraphics[width=.236\linewidth]{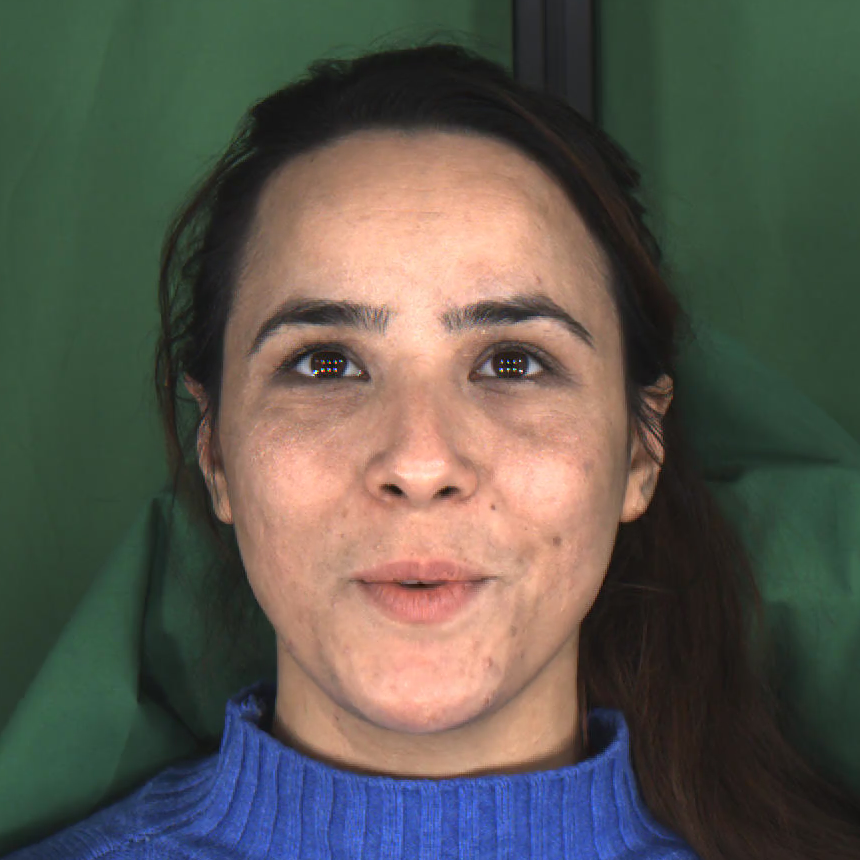}&\includegraphics[width=.236\linewidth]{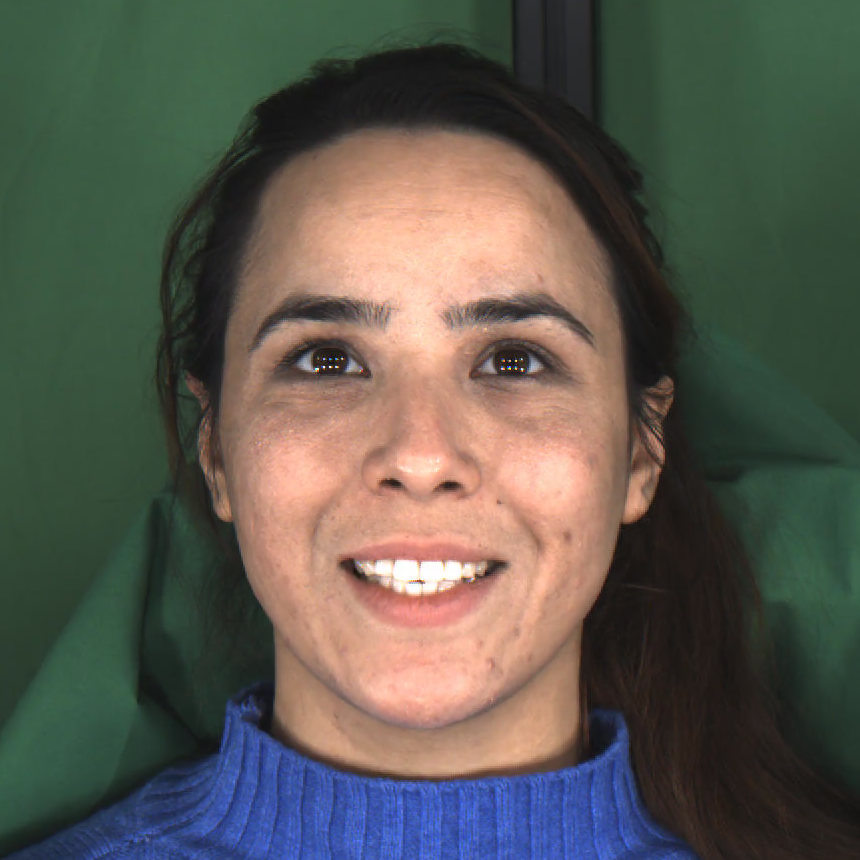}&\includegraphics[width=.236\linewidth]{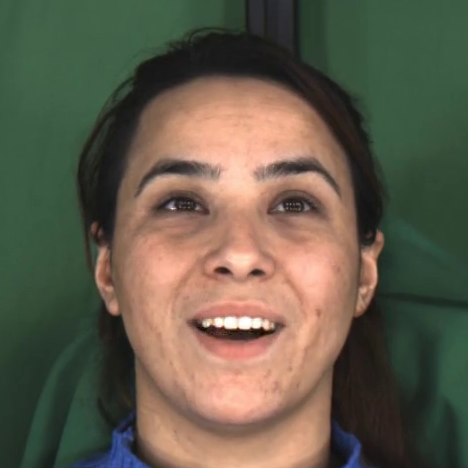}&\includegraphics[width=.236\linewidth]{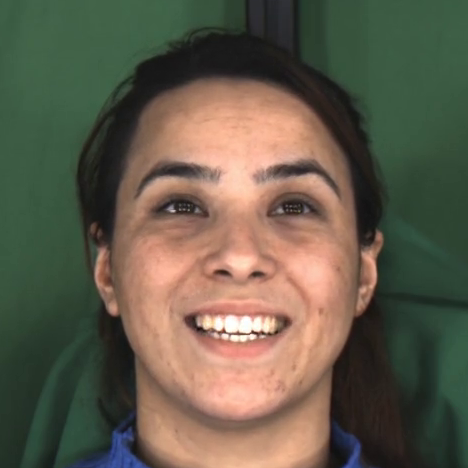}\\
\multicolumn{2}{c}{\footnotesize W036\enspace $\Delta_{12}=2.10$}&\multicolumn{2}{c}{\footnotesize W036\enspace $\Delta_{12}=1.05$}\\
\midrule
\multicolumn{2}{c}{\color{rec}\textbf{Gap 1.36}}&\multicolumn{2}{c}{\color{gen}\textbf{Gap 0.07}}
\end{tabular}
\endgroup
\end{minipage}\hfill
\begin{minipage}[t]{.51\linewidth}
\centering\small\textbf{(b) Remove speaker and emotion averages}\\[3pt]
\footnotesize AU12 matrix: ID 007 only $\cdot$ Example: Xemo M007, happy\\[2pt]
$\underbrace{0.976}_{\text{clip}}-\underbrace{0.382}_{\text{speaker}}-\underbrace{1.239}_{\text{emotion}}+\underbrace{0.567}_{\text{panel}}=\mathbf{-0.078}$\\[2pt]
\begin{tikzpicture}[x=.93cm,y=.32cm,font=\scriptsize]
\foreach \x/\nam in {0/Angry,1.38/Happy,2.76/Sad,4.14/Surprised}
\node at (\x,0){\nam};
\foreach \y/\lab/\col in {1/Real M007/tealA,2/Real W036/tealA,3/Xemo M007/rustA,4/Xemo W036/rustA}{
\node[anchor=east,text=\col] at (-.67,-\y){\textbf{\lab}};}
\foreach \x/\y/\v/\shade in {0/1/+0.184/17,1/1/-0.388/35,2/1/+0.254/23,3/1/-0.050/5,0/2/-0.173/16,1/2/+0.551/50,2/2/-0.185/17,3/2/-0.192/17,0/3/-0.086/8,1/3/-0.078/7,2/3/+0.150/14,3/3/+0.014/2,0/4/-0.073/7,1/4/-0.057/5,2/4/+0.078/7,3/4/+0.052/5}{
\pgfmathparse{\v<0?1:0}\ifnum\pgfmathresult=1\def\tone{orange}\else\def\tone{cyan}\fi
\fill[\tone!\shade] (1.38*\x-.67,-\y-.47) rectangle ++(1.34,.94);
\node at (1.38*\x,-\y){$\v$};}
\draw[darkA,thin] (.7,-.5) rectangle (2.06,-4.5);
\end{tikzpicture}\\[3pt]
\textbf{(c) Compare with independent history}\\[2pt]
\footnotesize History $A,B$: $\widehat S=\langle A,B\rangle=0.029764$\\[2pt]
Queries $D_1,\ldots,D_4$\\
$\widehat U=\langle (A+B)/2,\bar D\rangle=0.004597$\\[2pt]
$\widehat T=\mathrm{mean}_{i<j}\langle D_i,D_j\rangle=0.017616$\\[3pt]
\scriptsize\colorbox{darkA!7}{\begin{tabular}{ccc}
Alignment & Relative energy & Profile error\\
$\widehat b=\widehat U/\widehat S$ & $\widehat q=\widehat T/\widehat S$ & $\widehat L=1+\widehat q-2\widehat b$\\
\textbf{0.154}&\textbf{0.592}&\textbf{1.283}
\end{tabular}}
\end{minipage}
\endgroup
\caption{\textbf{A selected example of amplitude compression.} (a) Frames near the 5th and 95th percentiles of filtered AU12 for happy speech (ID 007). (b) For ID 007, centering each query across eight speakers and four emotions reveals opposite recorded deviations for these speakers and similar generated deviations. (c) Scores use six AUs and all four query IDs. The paired recordings in (a) illustrate the comparison. Only separate historical recordings define the reference for scoring.}
\label{fig:portraits}
\end{figure*}
%
\begin{table*}[t]
\caption{What does each score measure? The reference column describes the inputs used for scoring, separate from any conditioning supplied to the generator. A paired recording shows the target utterance. History consists of other utterances from the same speakers.}
\label{tab:metric-scope}
\centering
\begingroup
\small
\setlength{\tabcolsep}{3.3pt}
\renewcommand{\arraystretch}{1.12}
\begin{tabular*}{\textwidth}{@{}l@{\extracolsep{\fill}}lll@{}}
\toprule
Measure & Unit & Reference & Quantity assessed \\
\midrule
SSIM, PSNR & Frame pair & Paired recording & Image structure and pixel fidelity \\
IDcos & Frame pair & Paired recording & Similarity of facial identity embeddings \\
lipNME & Frame pair & Paired recording & Normalized lip landmark error \\
LSE-D, LSE-C & Clip & Driving audio & Audiovisual distance and sync confidence \\
EmoAcc, EmoProb & Clip & Emotion label & Class agreement and target probability \\
Mean AU range & Clip & None & Overall movement amplitude \\
PLAD$^{*}$ & Sequence & Habit reference & Distribution of lip articulation \\
Upper-face deviation$^{*}$ & Clip pair & Paired 3D motion & Difference in temporal variability \\
\midrule
\textbf{SEPA $b$} & Panel & Matched history & Signed agreement with speaker profiles \\
\textbf{Relative energy $q$} & Panel & History scale $S$ & Repeatable variation across utterances \\
\textbf{Error $L$} & Panel & Matched history & Normalized profile error $1+q-2b$ \\
\bottomrule
\end{tabular*}
\par\smallskip
\begin{minipage}{\textwidth}\footnotesize
$^{*}$PLAD \citep{tly} and upper-face deviation \citep{pes} are conceptual comparisons only. The final three scores use speaker-by-emotion interactions. Permuting entire generated profiles leaves $q$ unchanged but can change $b$ and $L$.
\end{minipage}
\endgroup
\end{table*}
Figure~\ref{fig:portraits}a shows two speakers whose ranges of lip-corner motion (AU12) differ by 1.36 during happy speech. The gap shrinks to 0.07 with Xemo-Talker \citep{xemo}. What accounts for the recorded gap? One speaker might simply move more in every emotion. To isolate what is distinctive about smiling, we compare each speaker's movement with what we would predict from their usual range and the average response to happiness. The two recorded smiles fall on opposite sides of that prediction. Both generated smiles fall close to it (Figure~\ref{fig:portraits}b).

Talking face benchmarks measure visual fidelity, identity preservation and lip synchronization \citep{chenbench,theo}. Other measures assess whether an expression follows an emotion prompt \citep{xia} or whether lip movements reproduce a person's articulation habits \citep{tly}. Yet even a generator that reproduces the distribution of smiles across speakers could exchange two people's characteristic responses. Detecting such an exchange requires comparing each person's expressions across emotions and checking whether the same differences recur across utterances.

We introduce \emph{Speaker--Emotion Profile Alignment} (SEPA) for this comparison. For each of six facial action units, we subtract the effects of speaker and emotion from the observed movement range. The remaining deviations form a speaker's profile. SEPA measures the slope of generated profiles on recorded ones. Cross-products between disjoint sets of utterances estimate the repeatable component of the recorded profiles, so the evaluator can score a new sentence using recordings of other sentences. We decompose profile error to distinguish a generator that suppresses differences among speakers from one that preserves variation but assigns it to the wrong people.

We evaluate seven model families on MEAD \citep{mead} and six shared configurations on CREMA-D \citep{cremad}. For the three shared emotions, the largest benchmark slopes are 0.265 and 0.076, compared with 0.801 and 1.072 for recordings. Raising PC-Talk's expression strength for everyone improves its score. Does it also matter who receives which strength? We derive adjustments from separate recordings and redistribute them among speakers. With the same set of commands per emotion, speakers' own adjustments yield higher alignment.

\section{Related Work}

\paragraph{Emotion control in talking face generation.}
EMOTE separates emotional expression from speech content in 3D animation \citep{emote}. DreamTalk uses diffusion to generate expressive talking heads from speech \citep{dream}. More recent systems control intensity frame by frame \citep{xu}, follow descriptions of emotional changes \citep{yang}, or condition motion on valence and arousal \citep{ce}. Even with the same instruction, two speakers can differ in how far their lip corners move. We examine whether these differences recur across utterances.

\paragraph{Personalized facial motion.}
Individual differences appear in spontaneous smiles \citep{schmidt}, and observers recognize people from smiles and speech movements \citep{lander,girges}. StyleTalk transfers speaking style from video \citep{style}. In 3D animation, Mimic disentangles style from speech content \citep{mimic}, while MemoryTalker uses audio to guide personalization \citep{mem}. TalkLikeYou compares distributions along three lip articulation axes using PLAD \citep{tly}. PESTalk evaluates upper-face variability against paired recordings \citep{pes}. SEPA isolates a specific component of style. A speaker who generally moves little may raise their brows unusually far in surprise, relative to both their usual range and the group's response.

\paragraph{Evaluating generated expressions.}
Talking-head benchmarks assess identity, visual quality, synchronization and natural movement \citep{chenbench,theo}. FMReward models human preferences for facial animation \citep{fmreward}, and EmoPref evaluates adherence to emotion prompts \citep{xia}. A generator could follow every prompt yet assign the broadest smiles to the wrong speakers. Such an exchange preserves the distribution of amplitudes within each emotion. We therefore distinguish repeatable variation ($q$) from alignment with the corresponding speaker's history ($b$) and report their joint contribution to normalized error ($L$) (Table~\ref{tab:metric-scope}).

\section{Speaker--Emotion Interactions}

\subsection{A crossed evaluation design}
Let $p\in\{1,\ldots,P\}$ index people, $e\in\{1,\ldots,E\}$ index emotions, and $\ell$ denote instructed intensity. We treat unspecified intensity as a separate stratum and suppress $\ell$ below. A clip $v$ maps to a descriptor $f(v)\in\R^d$. The population targets for a fixed panel of speakers are
\begin{equation}
 X_{pe}=\E[f(V^{r})\mid p,e,\ell],\quad
 Y_{pe}=\E[f(V^{g})\mid p,e,\ell].
\end{equation}
The ideal target averages over a common prompt policy and generation randomness. Our finite panel uses fixed clips and one rendering per query and condition. The superscripts $r,g$ denote recorded and generated clips. A generator receives the inputs described in Section~\ref{sec:design}. The evaluator observes separate historical clips of the person. This is a reference-set evaluation without a paired target video at scoring time.

For each feature we use the interaction residual of a balanced two-way ANOVA with speaker and emotion main effects,
\begin{equation}
 \mathcal C(X)_{pe}=X_{pe}-X_{p\cdot}-X_{\cdot e}+X_{\cdot\cdot},
 \label{eq:center}
\end{equation}
where dots denote uniform averages. We set $R=\mathcal C(X)$ and $G=\mathcal C(Y)$ componentwise. The row mean measures general movement level. The column mean captures a common response to each emotion. $R_{pe}$ measures how much a speaker departs from the additive prediction for that condition. Figure~\ref{fig:portraits}b shows the calculation for one AU. Exchanging profiles preserves the distribution of their magnitudes.

Centering discards global changes in movement and therefore cannot measure average expressiveness. Conversely, a multiplicative response $X_{pe}=a_p b_e$ leaves a nonzero interaction whenever both factors vary. The score captures departures from additivity, including such gain effects. It cannot identify a psychological preference for a particular emotion.

\subsection{Measuring expression amplitude}
We use the LibreFace \citep{libre} DISFA \citep{disfa} checkpoint to estimate six facial action unit (AU) channels. We interpolate valid measurements to 25 Hz and apply a three-sample median filter. For each filtered signal $a_j$ we compute
\begin{equation}
 f_j(v)=Q_{.95}(a_j)-Q_{.05}(a_j),\quad j\in\{1,2,4,6,12,15\}.
 \label{eq:amp}
\end{equation}
This range captures movement within a clip. A speaker who sustains a broad smile can have a smaller range than one who briefly smiles and relaxes. We therefore interpret the descriptor as excursion. It cannot measure a static expression or recover the timing of a smile. We keep channels separate in their original units and use a common scale across speakers. On MEAD, as a temporal sensitivity check, we substitute median absolute velocity, computed as 25 times the median absolute first difference. We also evaluate brow channels alone and exclude lip-corner channels to assess sensitivity to articulation.

\section{Speaker--Emotion Profile Alignment}
Define the inner product of two centered tensors as $\ip{A}{B}=(PEd)^{-1}\sum_{pej} A_{pej}B_{pej}$. Set
\begin{equation}
 S=\ip R R,\qquad T=\ip G G,\qquad U=\ip R G.
\end{equation}
Here $S$ and $T$ quantify real and generated interaction energy. $U$ measures their signed correspondence under the intended person labels. For $S>0$, define
\begin{equation}
 b=U/S,\qquad q=T/S,\qquad
 L=\|G-R\|^2/S.
 \label{eq:scores}
\end{equation}
SEPA ($b$) is the least-squares slope through the origin of generated interactions on recorded interactions. Its target is one. Even at this value a generator may add arbitrary orthogonal variation. We therefore report relative interaction energy $q$ and normalized profile error $L$ alongside SEPA.

\begin{proposition}\label{prop:loss}
For $S>0$ we have the following identities, with the second requiring $T>0$.
\begin{align}
 L &= (1-b)^2+(q-b^2) \label{eq:orth}\\
   &= (1-\sqrt q)^2+2\sqrt q(1-\rho),\label{eq:ang}
\end{align}
where $\rho=U/\sqrt{ST}$ for $T>0$. If $T=0$, $L=1$ and $\rho$ is undefined.
\end{proposition}
\begin{proof}
Write $G=bR+H$. Since $\ip H R=0$, the residual energy $\|H\|^2/S=q-b^2$. Expanding $\|G-R\|^2/S$ yields $1+q-2b$. Substitution of $b=\sqrt q\rho$ gives the second form.
\end{proof}

Equation~\ref{eq:orth} separates deviation along the recorded pattern from variation orthogonal to it. Equation~\ref{eq:ang} separates a change in magnitude from a change in direction. Table~\ref{tab:analytic} gives cases with known answers. A negative population $b$ indicates a projection opposite to the reference direction. Low $b$ alone cannot establish homogenization.

\begin{table}[t]
\caption{Analytical controls. These identities follow from the definitions. $\Pi$ is a uniformly random speaker permutation applied to all emotions. The last row gives expectations.}
\label{tab:analytic}
\centering\small
\begin{tabular}{@{}lccc@{}}
\toprule
Generated interaction & $b$ & $q$ & $L$\\ \midrule
Exact copy $G=R$ & 1&1&0\\
Additive only $G=0$ &0&0&1\\
Rescaled $G=cR$ & $c$&$c^2$&$(1-c)^2$\\
Exchange ($P=2$) & $-1$&1&4\\
Random assignment $G=\Pi R$ &0&1&2\\
\bottomrule
\end{tabular}
\end{table}

\paragraph{Why a population metric can fail.}
Permuting speaker rows preserves every empirical distribution of centered descriptors within an emotion. A score based only on these distributions assigns the same value before and after the permutation. Yet $\E_\Pi[(\Pi R)_{pe}]=0$ because every column is centered. Consequently $\E_\Pi U=0$. For two speakers, swapping rows gives $G=-R$. This counterexample applies to uncentered emotion marginals as well when speaker means coincide. It does not imply that every existing paired metric is insensitive to identity.

\subsection{Estimating correspondence across utterances}
For a noisy estimate $\widehat R=R+\varepsilon$ with zero-mean error, $\E\|\widehat R\|^2=S+\E\|\varepsilon\|^2$. Squaring a single estimate thus inflates apparent interaction energy. Following the cross-validated distance literature \citep{wal,rsa}, we center two disjoint blocks of recorded history, $A$ and $B$, and each of the $K=4$ query matrices $D_k$ separately. Let $\bar D=K^{-1}\sum_k D_k$. We compute
\begin{align}
 \widehat S&=\ip A B, &\widehat U&=\ip{(A+B)/2}{\bar D},\\
 \widehat T&=\binom K2^{-1}\sum_{i<j}\ip{D_i}{D_j}.\nonumber
\end{align}
We substitute these moments into $b$, $q$ and $L=1+q-2b$. The six pairs share clips. They provide one estimate of cross-utterance consistency. Under unbiased block errors with zero cross-moments, the three moment estimates are unbiased (Appendix~\ref{app:proof}). The ratios can still be biased. With a fixed script, the empirical moments also reflect any systematic differences between query slots.

\paragraph{When to abstain.}
If the lower endpoint of the speaker-bootstrap interval for $S$ is nonpositive, we report moments only and mark that stratum inconclusive. If $\widehat T\leq0$, we retain the signed moment and omit square-root diagnostics. Negative finite-sample loss or correlations beyond the population bounds are reported with intervals and flagged as unstable. Clipping would conceal weak identification.

\begin{table*}[t]
\centering
\caption{\textbf{Expression alignment and conventional metrics.} Each dataset has a shared query set and a held-out recording baseline. SEPA ($b$) and relative energy ($q$) target one. Normalized profile error ($L$) targets zero.}
\label{tab:mead-main}
\begingroup\small\setlength{\tabcolsep}{3.4pt}
\renewcommand{\arraystretch}{1.08}
\arrayrulecolor{slate}
\resizebox{\textwidth}{!}{%
\begin{tabular}{@{}l@{\hspace{4pt}}lrrrrrrr>{\columncolor{wash}\color{ink}\bfseries}rrr@{}}
\toprule
\multicolumn{2}{@{}l}{\textbf{Generation setting}}&\multicolumn{2}{c}{\textbf{Emotion and identity}}&\multicolumn{3}{c}{\textbf{Visual fidelity}}&\multicolumn{2}{c}{\textbf{Lip sync}}&\multicolumn{3}{c@{}}{\textcolor{ink}{\textbf{Expression profiles}}}\\
\cmidrule(r){1-2}\cmidrule(lr){3-4}\cmidrule(lr){5-7}\cmidrule(lr){8-9}\cmidrule(l){10-12}
Model & Variant & EmoAcc$\uparrow$ & IDcos$\uparrow$ & SSIM$\uparrow$ & PSNR$\uparrow$ & lipNME$\downarrow$ & LSE-D$\downarrow$ & LSE-C$\uparrow$ & SEPA & $q$ & $L\downarrow$ \\
\midrule
\multicolumn{12}{@{}l}{\color{ink}\textbf{A. MEAD} \quad\color{slate}\small 8 speakers, 4 emotions, 128 queries per condition\hspace{0pt}}\\
\addlinespace[2pt]
\rowcolor{slate!8}\multicolumn{2}{@{}l}{\textbf{Recordings}} & 38.3 & --- & --- & --- & --- & 7.933 & 6.838 & \cellcolor{ink!18}0.810 & 0.800 & 0.179 \\
\addlinespace[3pt]
\multicolumn{2}{@{}l}{Wav2Lip} & 0.0 & 0.7868 & 0.587 & 20.98 & 0.0784 & 6.618 & 8.548 & 0.026 & 0.008 & 0.956 \\
\multicolumn{2}{@{}l}{SadTalker} & 0.0 & 0.7722 & 0.576 & 20.65 & 0.0731 & 7.591 & 6.880 & \boldmath$-0.016$ & 0.009 & 1.041 \\
\multicolumn{2}{@{}l}{Hallo} & 0.0 & 0.7769 & 0.577 & 20.81 & 0.0663 & 8.430 & 6.000 & 0.029 & $-0.091$ & 0.850 \\
\addlinespace[3pt]
EDTalk & \textcolor{slate}{Label} & 20.3 & 0.5921 & 0.522 & 18.75 & 0.0700 & 8.045 & 6.262 & 0.095 & 1.727 & 2.538 \\
 & \textcolor{slate}{Self} & 0.0 & 0.6850 & 0.497 & 18.27 & 0.0858 & 8.096 & 6.073 & \boldmath$-0.072$ & 0.631 & 1.776 \\
 & \textcolor{slate}{Swap} & 0.0 & 0.6664 & 0.496 & 18.20 & 0.0836 & 8.006 & 6.233 & 0.071 & 0.351 & 1.210 \\
\addlinespace[3pt]
PC-Talk & \textcolor{slate}{Base} & 27.3 & 0.8084 & 0.596 & 21.04 & 0.0578 & 7.357 & 7.222 & 0.105 & 0.351 & 1.141 \\
 & \textcolor{slate}{Self} & 31.2 & 0.8091 & 0.594 & 21.01 & 0.0591 & 7.578 & 6.909 & 0.105 & 0.341 & 1.132 \\
 & \textcolor{slate}{Swap} & 30.5 & 0.8090 & 0.595 & 21.01 & 0.0591 & 7.573 & 6.923 & 0.098 & 0.340 & 1.144 \\
\addlinespace[3pt]
TalkLikeYou & \textcolor{slate}{Self} & 6.2 & 0.7903 & 0.599 & 21.17 & 0.0666 & 8.134 & 6.150 & \boldmath$-0.077$ & 0.701 & 1.855 \\
 & \textcolor{slate}{Swap} & 4.7 & 0.7839 & 0.595 & 21.07 & 0.0727 & 8.429 & 5.968 & 0.193 & 0.430 & 1.044 \\
\addlinespace[3pt]
\multicolumn{2}{@{}l}{Xemo-Talker} & 71.9 & 0.7844 & 0.581 & 21.00 & 0.0648 & 8.063 & 6.393 & 0.154 & 0.592 & 1.283 \\
\addlinespace[3pt]
\midrule
\multicolumn{12}{@{}l}{\color{ink}\textbf{B. CREMA-D} \quad\color{slate}\small 40 speakers, 3 emotions, 480 queries per condition\hspace{0pt}}\\
\addlinespace[2pt]
\rowcolor{slate!8}\multicolumn{2}{@{}l}{\textbf{Recordings}} & 24.0 & --- & --- & --- & --- & 7.164 & 6.408 & \cellcolor{ink!18}1.072 & 1.061 & $-0.083$ \\
\addlinespace[3pt]
PC-Talk & \textcolor{slate}{Base} & 0.2 & 0.8608 & 0.668 & 21.82 & 0.0519 & 7.227 & 6.860 & 0.039 & 0.076 & 0.998 \\
 & \textcolor{slate}{Self} & 0.4 & 0.8616 & 0.670 & 21.88 & 0.0501 & 7.511 & 6.499 & 0.049 & 0.082 & 0.983 \\
 & \textcolor{slate}{Swap} & 0.4 & 0.8618 & 0.670 & 21.87 & 0.0501 & 7.508 & 6.499 & 0.051 & 0.077 & 0.976 \\
\addlinespace[3pt]
TalkLikeYou & \textcolor{slate}{Self} & 1.7 & 0.8377 & 0.673 & 21.80 & 0.0479 & 7.798 & 5.606 & 0.025 & 0.063 & 1.014 \\
 & \textcolor{slate}{Swap} & 0.6 & 0.8266 & 0.658 & 21.57 & 0.0533 & 8.149 & 5.349 & \boldmath$-0.009$ & 0.084 & 1.101 \\
\addlinespace[3pt]
\multicolumn{2}{@{}l}{Xemo-Talker} & 50.6 & 0.7861 & 0.568 & 19.76 & 0.0664 & 8.417 & 4.689 & 0.076 & 0.252 & 1.101 \\
\bottomrule
\end{tabular}}
\par\smallskip
\begin{minipage}{\textwidth}\footnotesize
EmoAcc reports FER+ accuracy (\%), PSNR is in dB and LSE uses FaceMesh crops. The four paired visual measures (IDcos, SSIM, PSNR, lipNME) use 477 CREMA-D clips for PC-Talk and TalkLikeYou. All other reported measures use the full panels. Negative estimates of $q$ or $L$ can arise from cross-products and have no negative population interpretation.
\end{minipage}
\endgroup
\end{table*}
\section{Experimental Design}\label{sec:design}
\paragraph{Two panels.}
On MEAD \citep{mead}, eight speakers each perform four emotions (anger, happiness, sadness and surprise) at level 2. Four queries per cell yield 128 clips for each of 12 configurations. IDs 001, 002, 007 and 008 define queries, 009 supplies references and 015 supports rater comparisons. IDs alone cannot establish transcript identity.

On CREMA-D \citep{cremad}, we use the three shared emotions and hold out four fixed sentences for every speaker and emotion. Two disjoint sets of three other sentences define history. We assess repeatability on 75 speakers and sample 40 of them for generation, yielding 480 queries per configuration. We recompute the recorded baseline on these same 40. Appendix~\ref{app:data} details the splits and exclusions. Neither panel separates recording sessions.

\paragraph{Conditioning.}
We fix the portrait and audio per query. Wav2Lip \citep{wav}, SadTalker \citep{sad} and Hallo \citep{hallo} use audio. EDTalk \citep{ed} uses an expression video or preset. The shared configurations comprise Xemo-Talker \citep{xemo} with an emotion label, PC-Talk \citep{pc} with an emotion command and optional style video, and TalkLikeYou \citep{tly} with a habit reference. Self and Swap change the reference identity within emotion. The published EDTalk split creates a risk of training overlap (Appendix~\ref{app:run}).

\begin{figure*}[t]
\centering\includegraphics[width=\linewidth]{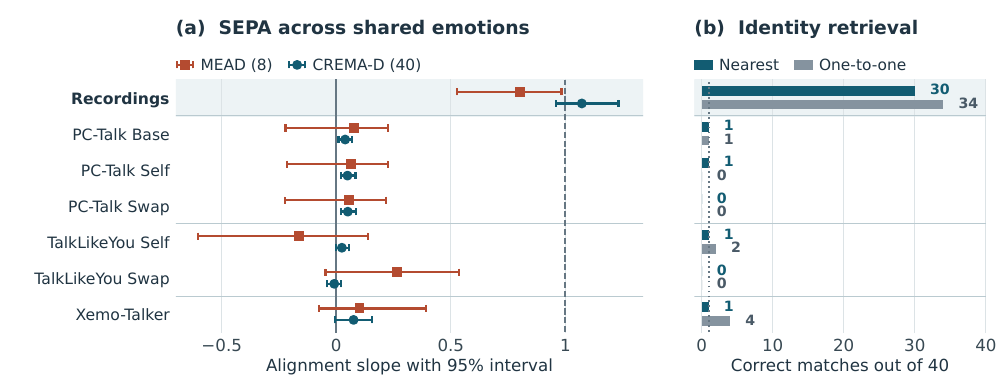}
\caption{\textbf{Replication across shared emotions.} (a) SEPA on anger, happiness and sadness, with pointwise speaker-bootstrap intervals. Both panels use four queries per cell. (b) CREMA-D cosine retrieval uses either independent nearest neighbors or a one-to-one assignment. The dotted line marks one expected correct match under uniform guessing.}
\label{fig:cross}
\end{figure*}
\paragraph{Inference.}
We resample speakers 2,000 times within each panel, recomputing centering and all moments. Paired contrasts share draws. Percentile intervals are pointwise and conditional on prompts and donors. We test identity correspondence by permuting whole histories, assuming exchangeability within the permutation sets (Appendix~\ref{app:data}).

\section{Results}
\subsection{Reproducibility of recorded profiles}
MEAD recordings yield $b=0.810$ $[0.592,0.961]$. The true assignment ranks first among 576 group-restricted permutations. On 75 CREMA-D speakers, $b=1.092$ $[0.993,1.214]$, with $q=1.086$ and $L=-0.098$ $[-0.234,0.030]$. No sampled permutation matches the observed correspondence. The negative error estimate is compatible with zero.

\paragraph{Contribution of movement gains.}
Across 75 CREMA-D actors, predicting each held-out AU range from the speaker's historical mean for that emotion reduces mean squared error by 9.6\% relative to fitting a separate gain per speaker and AU. On three-emotion MEAD the improvement is only 0.5\% and the paired interval includes zero (Table~\ref{tab:gainall}).

\subsection{Cross-dataset consistency}
Table~\ref{tab:mead-main} reports each panel in its original form. We then drop surprise from MEAD and recompute every mean and cross-product for the three common emotions (Figure~\ref{fig:cross}). Recording slopes are 0.801 on MEAD and 1.072 on CREMA-D. Benchmark slopes for generators range from $-0.162$ to 0.265 and $-0.009$ to 0.076, respectively. All twelve paired intervals for generated minus recorded slopes lie below zero. PC-Talk's three CREMA-D intervals for $b$ itself lie above zero. A small positive signal can coexist with a large deficit relative to recordings.

\begin{figure*}[t]
\centering
\includegraphics[width=\textwidth]{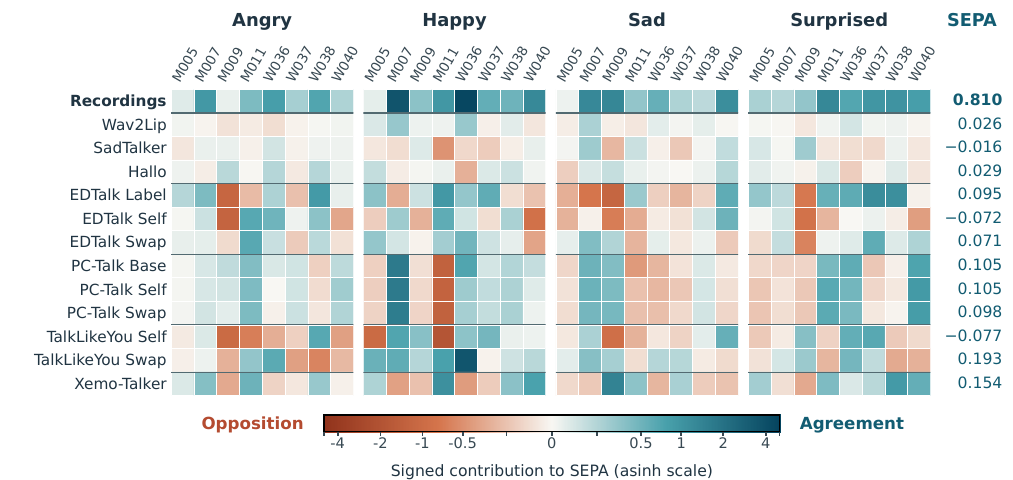}
\caption{\textbf{How MEAD speaker--emotion pairs contribute to SEPA.} Each cell is the inner product of the double-centered query and historical amplitude profiles, averaged over six AU channels and divided by the shared signal estimate $S$. The 32 cells in each row average to $b$. Teal indicates agreement and orange indicates opposition. A common inverse hyperbolic sine scale preserves the sign and compresses extreme values.}
\label{fig:mead-alignment}
\end{figure*}
\paragraph{Emotion classification and appearance.}
FER+ recognizes more Xemo-Talker clips than recordings on both panels (92 vs.\ 49 of 128 and 243 vs.\ 115 of 480). On CREMA-D it recognizes only one of 160 recordings each for anger and sadness. On MEAD it labels every EDTalk Self and Swap clip neutral. Detector accuracy alone offers little evidence about perceived expression. Appendix~\ref{app:refcheck} tests whether AU ranges distinguish the instructed emotions.

\subsection{Variation and correspondence}
On MEAD, positive and negative contributions can cancel (Figure~\ref{fig:mead-alignment}). Wav2Lip and SadTalker show little repeatable variation ($q<0.01$). EDTalk Label shows considerable variation ($q=1.727$) but weak alignment ($b=0.095$). Hallo's negative estimate of $q$ mechanically reduces $L$. Omitting query 007 changes $q$ from $-0.091$ to 0.052. Appendix~\ref{app:diagnostics} separates magnitude from direction.

\paragraph{SEPA and cosine similarity.}
Scaling centered CREMA-D recordings by 0.5 or 1.5 leaves cosine at 0.826 but changes the slope to 0.536 or 1.608. Reassigning profiles preserves energy while disrupting correspondence. Appendix~\ref{app:controls} compares these transformations and independent noise with concordance and squared error.

\subsection{Effect of speaker-matched references}
\begin{table}[t]
\centering
\caption{Self minus Swap in SEPA. M4 and M3 use four and three MEAD emotions. C3 uses three CREMA-D emotions. Intervals are paired, pointwise 95\% intervals.}
\label{tab:swap}
\small\setlength{\tabcolsep}{4pt}
\begin{tabular}{@{}llrr@{}}
\toprule
Family & Panel & $\Delta b$ & Interval\\\midrule
EDTalk & M4 & $-0.143$ & $[-0.354,-0.013]$\\
PC-Talk & M4 & 0.007 & $[-0.019,0.023]$\\
 & M3 & 0.008 & $[-0.015,0.023]$\\
 & C3 & $-0.001$ & $[-0.005,0.003]$\\
TalkLikeYou & M4 & $-0.271$ & $[-0.669,0.095]$\\
 & M3 & $-0.427$ & $[-0.983,0.066]$\\
 & C3 & 0.033 & $[0.004,0.065]$\\
\bottomrule
\end{tabular}
\end{table}
Self minus Swap is negative for EDTalk on MEAD ($-0.143$) and positive for TalkLikeYou on CREMA-D ($0.033$). Both pointwise intervals exclude zero (Table~\ref{tab:swap}). PC-Talk changes little in aggregate despite measurable AU differences (Appendix~\ref{app:refcheck}). These exploratory contrasts use one donor per speaker.

\subsection{Sensitivity to measurement choices}
Using only brow channels gives recorded slopes of 0.971 on MEAD and 1.137 on CREMA-D, versus generated maxima of 0.309 and 0.075. Omitting either lip-corner channel or any other single AU on CREMA-D leaves recorded slopes above 1.01 and generated slopes below 0.10. Appendix~\ref{app:lips} examines AU12 separately.

\subsection{Speaker retrieval from expression profiles}\label{sec:match}
On CREMA-D we flatten three emotions and six centered AU ranges into an 18-dimensional vector. Cosine nearest-neighbor retrieval matches 30 of 40 recordings to the correct history, versus zero or one for each generated condition. One-to-one cosine assignment yields 34 correct recording matches and at most four for generators (Table~\ref{tab:cdretr}). No appearance embedding enters retrieval.

MEAD retrieval is exploratory given the four candidates per group (Table~\ref{tab:match}).
%
\subsection{Speaker-specific strength calibration}
\label{sec:cal}
\paragraph{Signal in the reference.}
For each of 40 CREMA-D speakers, we score one TAI recording per emotion against the two history blocks. The slope falls from 1.093 to 0.113 when we reassign entire profiles cyclically. The paired difference is 0.979 $[0.661,1.324]$.
\begin{figure}[t]
\centering
\includegraphics[width=\linewidth]{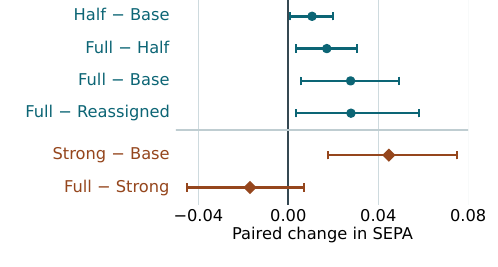}
\caption{PC-Talk on 40 CREMA-D speakers. Bars show pointwise 95\% paired bootstrap intervals. Diamonds mark comparisons involving a uniform strength of 0.75.}
\label{fig:cal}
\end{figure}

\paragraph{Two ways to change expression.}
The double-centered mean of six TAI ranges determines an adjustment to PC-Talk's default strength of 0.5 (Base). We apply half or all of it (Half, Full), or give each speaker a donor's full adjustment for the same emotion (Reassigned). Strong sets every command to 0.75. All conditions use the same portraits and audio without a style video.

\paragraph{Holding the command distribution fixed.}
Full exceeds Half by 0.017 $[0.004,0.031]$ in $b$ (Figure~\ref{fig:cal}). Reassigning the same strengths within emotion reduces $b$ by 0.028 $[0.004,0.058]$. Full minus Reassigned gives $\Delta\widehat\rho=0.091$ $[0.014,0.187]$ and $\Delta q=0.002$ $[-0.019,0.021]$. Cosine and concordance also detect the assignment effect.

\paragraph{Raising strength uniformly.}
Strong has the highest estimated slope in Table~\ref{tab:assigned} among the PC-Talk settings. For Full minus Strong, the interval for $b$ spans zero ($-0.017$ $[-0.045,0.007]$). Strong produces more repeatable variation, with no clear directional advantage for either setting. A separate motion transfer control yields an uncertain own-minus-donor difference of 0.021 $[-0.015,0.073]$ (Appendix~\ref{app:intervene}).
\begin{table}[t]
\centering
\caption{CREMA-D calibration. Each PC-Talk setting uses 480 queries. A single TAI clip per cell supports estimation of $b$ but lacks replicates for $q$ and $\widehat\rho$.}
\label{tab:assigned}
\small\setlength{\tabcolsep}{2pt}
\begin{tabular*}{\linewidth}{@{\extracolsep{\fill}}lrrr@{}}
\toprule
Condition & $b$ [95\% interval] & $q$ & $\widehat\rho$\\\midrule
Recordings & 1.072 [0.959, 1.232] & 1.061 & 1.041\\
TAI, own & 1.093 [0.952, 1.251] & --- & ---\\
TAI, reassigned & 0.113 [$-0.167$, 0.372] & --- & ---\\\midrule
\multicolumn{4}{@{}l}{\emph{PC-Talk}}\\
Base & .039 [.010, .071] & .076 & .141\\
Half & .050 [.019, .082] & .079 & .177\\
Full & .067 [.028, .106] & .092 & .221\\
Reassigned & .039 [.001, .079] & .090 & .130\\
Strong & .084 [.036, .136] & .155 & .213\\
\bottomrule
\end{tabular*}
\end{table}
%
\subsection{Human judgments of expression amplitude}
\label{sec:expertstudy}
Three AI researchers independent of the author team provided informed consent. The study underwent ethics review (Appendix~\ref{app:raters}). Each researcher assessed 128 pairs (8 speakers, 4 emotions, 4 contrasts) at MEAD level 2. Each trial showed a recording of the same speaker and emotion (ID 015) and two silent outputs driven by the same utterance. We hid model names. Raters chose the closer match in movement range (Q1) and the more natural motion (Q2), with ties and abstentions allowed. We randomized order and excluded four practice trials and eight reversed repeats per rater.

On 59 of 128 trials, a majority chose one candidate for amplitude. The contribution to $b$ agreed with 58.6\% of these decisions (speaker-weighted 95\% interval 42.0--75.2\%). The interval includes chance, and no paired advantage over the comparators emerged. On 45 of the 50 trials with directional majorities for both questions, raters chose the same candidate. A clip's contribution rewards motion along the historical direction even when it overshoots. These judgments leave the perceptual relevance of the full profile unresolved (Appendix~\ref{app:raters}).
%
\section{Interpreting profile alignment}
\begin{table}[!ht]
\centering
\caption{CREMA-D profiles (40 speakers). Cosine, concordance (CCC) and mean squared error (MSE) compare the same flattened, centered history and query means. SEPA uses independent history blocks to estimate its denominator.}
\label{tab:direct}
\small\setlength{\tabcolsep}{2.6pt}
\begin{tabular*}{\linewidth}{@{\extracolsep{\fill}}lrrrr@{}}
\toprule
Condition & Cosine & CCC & MSE & SEPA \\\midrule
Recordings & .826 & .825 & .0305 & 1.072\\
PC-Talk Base & .119 & .060 & .0824 & .039\\
PC-Talk Self & .145 & .075 & .0814 & .049\\
PC-Talk Swap & .152 & .077 & .0810 & .051\\
TalkLikeYou Self & .077 & .038 & .0840 & .025\\
TalkLikeYou Swap & $-.024$ & $-.013$ & .0898 & $-.009$\\
Xemo-Talker & .130 & .101 & .0901 & .076\\
\bottomrule
\end{tabular*}
\end{table}

\paragraph{Metric-dependent rankings.}
Every measure in Table~\ref{tab:direct} separates recordings from generated profiles. The choice matters when interpreting two imperfect outputs. PC-Talk Swap has a higher cosine than Xemo-Talker (0.152 vs.\ 0.130), but a lower slope (0.051 vs.\ 0.076). Its profile points slightly closer to the recorded direction while carrying less repeatable energy ($q=0.077$ vs.\ 0.252). These point estimates illustrate why directional similarity and the magnitude of aligned movement answer different questions. They do not establish an ordering of the two systems.

\paragraph{Separating measurement noise from variation.}
In the independent-noise control, increasing the noise standard deviation to twice that of the centered query features lowers mean cosine from 0.826 to 0.571 and mean concordance from 0.825 to 0.521. Mean SEPA changes from 1.072 to 1.077, but its standard deviation across draws reaches 0.067. Cross-products suppress independent noise but can preserve tracking errors that recur for a given speaker and emotion.

\paragraph{Sensitivity to reference set size.}
Reducing the history from six to two utterances per emotion on CREMA-D changes the mean recorded slope from 1.072 to 1.117 across balanced sentence selections. The largest mean benchmark slope among generators changes from 0.076 to 0.078. Stable averages can mask individual uncertainty. Report the historical signal and its interval before interpreting ratios, especially when the denominator is small.

\paragraph{Scope of interpretation.}
A speaker can consistently raise their brows in one condition because of habitual expression, articulation, or the way a detector responds to their face. Matching sentences across actors controls one source of variation. The protocol still permits effects shared across a recording session. A stronger test would repeat recordings on a different day and score them with a second detector. The results here support a diagnostic of recorded expression patterns under the specified conditions.

\paragraph{Magnitude and directional alignment.}
On the 40-speaker panel, $\sqrt{q}$ is 0.393 for Strong and 0.303 for Full. Their directional estimates are 0.213 and 0.221. For Full minus Strong, $\Delta q=-0.063$ $[-0.103,-0.036]$ and $\Delta\widehat\rho=0.007$ $[-0.056,0.070]$. Thus the larger magnitude accounts for Strong's higher point estimate of $b=\sqrt q\,\rho$. Its estimated error is also higher, although the paired interval includes zero. A slope increase alone cannot tell us whether a model used a personal reference. Holding the command distribution fixed, matching speakers to their own settings reduces $L$ by 0.054 $[0.008,0.107]$. This result concerns measured movement across emotions. It gives no guarantee of greater perceived resemblance.

\paragraph{Sensitivity to style conditioning.}
On 12 speakers, swapping PC-Talk's style video changes RGB values by 0.00136 on average on a unit scale. Rendering Base twice gives 0.00143. These differences alone cannot establish reference dependence.
\section{Conclusion}
A higher alignment score can arise even when a generator receives no personal expression reference. Across MEAD and CREMA-D, the six shared configurations reproduced less of the recorded speaker--emotion pattern than held-out performances. Two interventions with PC-Talk help explain that gap. Increasing expression strength uniformly raised both repeatable variation and alignment with recorded profiles. Assigning personalized strengths to the intended speakers also improved alignment compared with redistributing the same strengths among speakers. The latter contrast isolates the contribution of identity assignment while holding the command distribution fixed. Neither comparison establishes that personalization outperforms a stronger uniform setting. Cosine similarity and concordance also detected the assignment effect. SEPA adds a quantitative account of how much movement projects onto the recorded pattern and how that projection depends on magnitude and direction. These findings concern facial excursions measured on scripted speech. Our raters judged individual performances, leaving open whether viewers perceive the same differences when comparing a speaker's expressions across emotions.

\clearpage
\section*{Impact Statement}
Facial dynamics can support identity verification and forgery detection \citep{idreveal,avatar}. Profile matching can aid authorized avatar audits and expose speakers to linkage or impersonation. We would release aggregate results and code while withholding identifiable templates and individual judgments.

\section*{AI Disclosure Statement}
We used ChatGPT to help refine the research questions, debug code and draft and revise the figures. We ran the experiments on MEAD and CREMA-D and tested the scoring code on synthetic profiles with known alignment. We compared estimates from the released implementation with saved experimental results. The authors take responsibility for the methods, code, results, references, and conclusions.

\clearpage
\appendix
\onecolumn

\section{Statistical details}\label{app:proof}
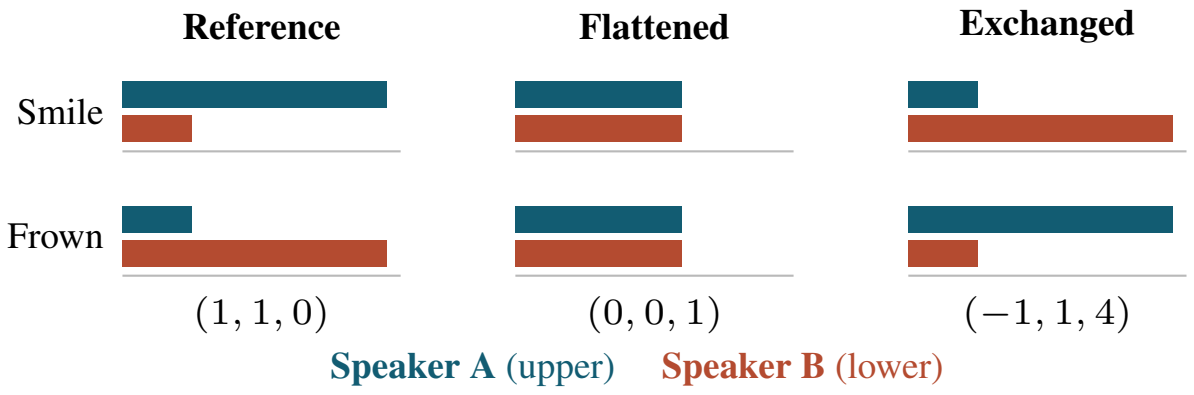
\begin{figure}[ht]
\centering
\begin{tikzpicture}[x=.46cm,y=.47cm,font=\scriptsize]
\definecolor{ink}{HTML}{125C72}
\definecolor{rust}{HTML}{B44B30}
\foreach \x/\lab in {0/Reference,5.65/Flattened,11.3/Exchanged}{
\node[font=\scriptsize\bfseries] at (\x+2,3.65){\lab};
\foreach \y/\l in {2.45/Smile,.7/Frown}{
\draw[gray!55] (\x,\y-.56)--(\x+4,\y-.56);
\ifdim\x pt=0pt\node[anchor=east] at (\x,\y){\l};\fi
}}
\foreach \x/\y/\a/\b in {0/2.45/3.8/1,0/.7/1/3.8,5.65/2.45/2.4/2.4,5.65/.7/2.4/2.4,11.3/2.45/1/3.8,11.3/.7/3.8/1}{
\fill[ink] (\x,\y+.05) rectangle ++(\a,.37);
\fill[rust] (\x,\y-.43) rectangle ++(\b,.37);}
\node at (2,-.41){$(1,1,0)$};
\node at (7.65,-.41){$(0,0,1)$};
\node at (13.3,-.41){$(-1,1,4)$};
\node at (7.4,-1.17){\textcolor{ink}{\textbf{Speaker A} (upper)} \quad \textcolor{rust}{\textbf{Speaker B} (lower)}};
\end{tikzpicture}
\caption{\textbf{Two ways to lose personalization.} Bars show hypothetical movement amplitudes. Triples give $(b,q,L)$ for each panel. Flattening removes all interaction. Exchanging the two speakers preserves the variation ($q=1$) while reversing its alignment ($b=-1$). Both changes preserve each speaker's overall mean.}
\label{fig:toy}
\end{figure}
Figure~\ref{fig:toy} illustrates how flattening and exchanging profiles affect the three quantities.
\paragraph{Moment estimates.}
Let $R_A=R+\epsilon_A$ and $R_B=R+\epsilon_B$. Assume conditional on the panel that $\E\epsilon_A=\E\epsilon_B=0$ and $\E\ip{\epsilon_A}{\epsilon_B}=0$. Then
\[
 \E\widehat S=S+\ip{R}{\E\epsilon_A+\E\epsilon_B}+\E\ip{\epsilon_A}{\epsilon_B}=S.
\]
The same expansion applies to $\widehat T$. For $\widehat U$, the average of $2K$ history--query cross-products, it suffices that each real block error has zero expected inner product with each query block error. Centering is linear and preserves independence across blocks. It induces dependence within a block, which precludes treating individual cells as independent observations.

Disjoint draws without replacement from a fixed script can induce finite-population dependence. The unbiasedness statement concerns independent draws from an utterance population. On a fixed script, we treat the estimates as descriptive and check single-ID omissions on MEAD. A shared detector bias does not vanish by cross-fitting.

\section{Datasets and panel construction}\label{app:data}
\begin{table}[!ht]
\centering
\caption{Analysis samples. History counts exclude conditioning and rating references. The 40 CREMA-D speakers are a subset of the 75. The MEAD three-emotion analysis reuses existing clips. Neither subset adds videos to the total.}
\label{tab:counts}
\small
\begin{tabular*}{\linewidth}{@{\extracolsep{\fill}}lrrrrrr@{}}
\toprule
Panel & Speakers & Emotions & History & Real queries & Configurations & Generated\\\midrule
MEAD level 2 & 8 & 4 & 718 & 128 & 12 & 1,536\\
CREMA-D repeatability & 75 & 3 & 1,350 & 900 & --- & ---\\
CREMA-D generation & 40 & 3 & 720 & 480 & 6 & 2,880\\
\bottomrule
\end{tabular*}
\end{table}

\paragraph{Complementary designs.}
MEAD \citep{mead} provides frontal performances at labeled intensities. We retain surprise for the broader generator comparison. For replication, we remove surprise from both histories and queries and recompute row means, column means and the normalization signal $S$. The eight speakers then provide 96 queries per shared condition. CREMA-D \citep{cremad} provides scripted performances by 91 actors across 7,442 clips. The sentence codes let us hold utterances fixed across actors and emotions. We use angry, happy and sad clips marked XX (unspecified intensity). This aligns emotion categories across datasets without assuming equivalence to MEAD level 2.

\paragraph{CREMA-D split.}
Each speaker contributes three sentences to block A (ITH, IWL, MTI), three to block B (TIE, WSI, IWW) and four to the query set (DFA, IOM, ITS, TSI) in each emotion. We reserve TAI for the neutral portrait and emotion-specific reference videos. We exclude the separate IEO intensity series. No query sentence enters history or style conditioning.

\paragraph{Eligibility and selection.}
Of 2,730 expected history and query files, nine were absent under the expected names and we excluded two known malformed recordings (1064 TIE SAD and 1076 MTI SAD). Fourteen further clips failed the face or decoding check (five angry, four happy and five sad). Requiring all 30 clips left 75 actors. Of these, 40 were selected without replacement by taking the first entries of a NumPy default-generator permutation of sorted IDs (seed 2027). Swap uses the next actor cyclically in that order. We fix this donor assignment for all queries.

\paragraph{Input audit.}
We used external WAV files for 479 queries. For 1004 IOM HAP we used the embedded track after checking video timestamps, audio duration and onset. The maximum allowed duration mismatch was 0.32\,s. All configurations yielded 480 AU and synchronization records. The same three clips fell below the 80\% paired-frame criterion for PC-Talk and TalkLikeYou (1015 IOM HAP, 1018 DFA HAP and 1018 DFA SAD). Restricting Xemo-Talker to the same 477 clips changes IDcos from 0.7861 to 0.7860.

\paragraph{Permutation tests.}
We permute whole speaker profiles across identities and use the upper tail of $\widehat U$. MEAD uses all 576 within-group assignments. Their mean slope is 0.236 for recordings because global centering leaves group means intact. The zero expectation in Table~\ref{tab:analytic} concerns unrestricted permutations. CREMA-D uses 2,000 unrestricted random permutations and a plus-one correction ($p=1/2001$ on the 75-person panel). Both tests require exchangeability under the specified null.
\section{MEAD evaluation details and robustness}\label{app:run}
\paragraph{Split construction.}
In order, speakers are M005, M007, M009, M011, W036, W037, W038 and W040. The four emotions are angry, happy, sad and surprised. For each zero-based speaker and emotion index $(i,j)$, take sorted file IDs available at all three intensities in that cell, excluding 1, 2, 7, 8, 9 and 15. Shuffle with NumPy's default generator seeded by $417+4i+j$ and alternate entries between blocks. Use level 2 videos for the primary comparison. Each block enters the target with equal weight. Development scaling divides each channel by its interquartile range over level 2 clips from M003 and W039, floored at 0.001.

\paragraph{Training overlap and scope.}
EDTalk reports 43 accessible MEAD speakers, with M003, M030, W009 and W015 reserved for testing and the remainder used for training \citep[supplement]{ed}. None of our eight test speakers is in that held-out set. The published split assigns every one of our eight speakers present in that pool to training. We could not verify the exact training roster for the released weights. For the other configurations we likewise treat exposure as unknown. The disjointness of evaluation clips concerns our scoring protocol only.

\paragraph{Reference construction.}
The next person cyclically within each four-person identifier group supplies the Swap reference. The reference video uses ID 009 in the target emotion. EDTalk uses a common pose driver and either an expression clip or predefined weights. PC-Talk uses person index 192, lip scale 0.6 and emotion strength 0.5. PC-Talk and TalkLikeYou references are converted to 100 frames at 25 Hz, repeating short inputs as needed. TalkLikeYou uses the neutral option and audio-driven pose. Xemo-Talker receives the emotion name. A neutral portrait and the target query audio are shared across conditions.

\paragraph{Measurement.}
The AU pipeline requires at least 90\% valid samples, approximately one second of coverage and no internal gap exceeding 120 ms beyond a sampling interval. Conventional visual metrics sample at 5 Hz with five-point alignment to $112\times112$ pixels. We average FER+ probabilities across valid frames before selecting one of eight labels, including neutral. IDcos averages normalized SFace embedding dot products. The lip score averages distances across 20 aligned mouth landmarks divided by 35.2372. Paired-frame coverage averages 92.7\% to 99.4\% across generated conditions. SyncNet uses 25 Hz FaceMesh tracks, $224\times224$ crops, 16 kHz audio and a 15-frame search radius. Scores depend on this crop protocol.

\begin{table}[!ht]
\centering
\caption{Alignment sensitivity. Upper includes AU1, 2 and 4. No lips adds AU6. IQR rescales the six channels. Velocity uses median absolute speed. Omission columns show the range of recomputed amplitude slopes. Rank counts restricted assignments at least as large as observed out of 576. The final column gives pointwise paired 95\% intervals for the amplitude slope difference from real.}
\resizebox{\textwidth}{!}{\begin{tabular}{@{}lrrrrrccrc@{}}
\toprule
Condition & Full & Upper & No lips & IQR & Velocity & Omit speaker & Omit ID & Rank & $b_{g}-b_{r}$ interval\\\midrule
Real & $0.810$ & $0.971$ & $0.815$ & $0.788$ & $0.643$ & $[0.738,0.883]$ & $[0.754,0.904]$ & 1 & --- \\
Wav2Lip & $0.026$ & $0.021$ & $0.016$ & $0.026$ & $0.059$ & $[0.010,0.037]$ & $[0.015,0.034]$ & 36 & $[-0.924,-0.571]$ \\
SadTalker & $-0.016$ & $-0.019$ & $-0.011$ & $0.014$ & $0.053$ & $[-0.033,0.001]$ & $[-0.058,0.035]$ & 103 & $[-1.003,-0.584]$ \\
Hallo & $0.029$ & $0.130$ & $0.044$ & $0.087$ & $-0.014$ & $[0.016,0.049]$ & $[-0.004,0.058]$ & 130 & $[-0.949,-0.546]$ \\
EDTalk Label & $0.095$ & $-0.107$ & $-0.006$ & $0.198$ & $0.295$ & $[0.034,0.242]$ & $[0.071,0.125]$ & 210 & $[-0.929,-0.414]$ \\
EDTalk Self & $-0.072$ & $-0.304$ & $-0.111$ & $-0.131$ & $0.015$ & $[-0.122,0.043]$ & $[-0.081,-0.067]$ & 406 & $[-1.095,-0.705]$ \\
EDTalk Swap & $0.071$ & $-0.013$ & $0.059$ & $-0.001$ & $0.047$ & $[0.055,0.107]$ & $[0.067,0.078]$ & 154 & $[-0.888,-0.544]$ \\
PC-Talk Base & $0.105$ & $0.109$ & $0.133$ & $0.059$ & $0.110$ & $[0.038,0.160]$ & $[0.096,0.115]$ & 109 & $[-0.911,-0.496]$ \\
PC-Talk Self & $0.105$ & $0.128$ & $0.134$ & $0.070$ & $0.169$ & $[0.035,0.139]$ & $[0.092,0.118]$ & 92 & $[-0.910,-0.480]$ \\
PC-Talk Swap & $0.098$ & $0.126$ & $0.129$ & $0.063$ & $0.245$ & $[0.033,0.134]$ & $[0.078,0.114]$ & 90 & $[-0.910,-0.489]$ \\
TalkLikeYou Self & $-0.077$ & $-0.055$ & $-0.082$ & $-0.065$ & $-0.064$ & $[-0.152,0.034]$ & $[-0.104,-0.054]$ & 391 & $[-1.145,-0.713]$ \\
TalkLikeYou Swap & $0.193$ & $-0.048$ & $0.089$ & $0.082$ & $0.247$ & $[0.025,0.245]$ & $[0.151,0.223]$ & 26 & $[-0.921,-0.361]$ \\
Xemo-Talker & $0.154$ & $0.309$ & $0.163$ & $0.288$ & $0.211$ & $[0.082,0.234]$ & $[0.142,0.165]$ & 34 & $[-0.906,-0.341]$ \\

\bottomrule
\end{tabular}}
\end{table}
\section{Predicting real facial movement from history}\label{app:gain}
Let $H_{pe}$ be the uncentered mean of the two historical block means, $a_p=H_{p\cdot}$ the speaker's six-channel mean, and $v_e=H_{\cdot e}-H_{\cdot\cdot}$ the cohort's emotion contrast. The additive prediction is $a_p+v_e$. For a restricted gain model we hold the contrast fixed and fit one nonnegative coefficient by least squares across emotions and channels,
\[
 g_p=\max\left(0,\frac{\sum_e (H_{pe}-a_p)^\top v_e}{\sum_e v_e^\top v_e}\right),\qquad
 \widehat X^{\rm gain}_{pe}=a_p+g_p v_e .
\]
The additive predictor sets $g_p=1$. The per-AU predictor fits the same nonnegative regression separately for each channel, replacing dot products with scalar products. The full predictor uses $H_{pe}$. We average errors across held-out clips and channels and refit all gains and contrasts on each speaker bootstrap draw. This tests new performances by familiar speakers. It cannot rule out other low-rank models or systematic detector responses.
\begin{table}[!ht]
\centering
\caption{Predicting held-out recordings. $\Delta$ is the MSE of the per-AU gain model minus the full model's MSE. The intervals condition on the sentences and resample speakers. Smaller MSE is better.}
\label{tab:gainall}
\small
\begin{tabular*}{\linewidth}{@{\extracolsep{\fill}}lrrrrr@{}}
\toprule
Three emotions & Additive & Single gain & Per-AU gain & Full & $\Delta$ [95\% interval] \\\midrule
MEAD (8) & .0811 & .0725 & .0649 & .0646 & $.0003\ [-.0026,.0041]$\\
CREMA-D (40) & .2243 & .2073 & .1814 & .1627 & $.0187\ [.0087,.0311]$\\
CREMA-D (75) & .2261 & .2087 & .1836 & .1660 & $.0175\ [.0097,.0251]$\\
\bottomrule
\end{tabular*}
\end{table}
\section{Cross-dataset estimates and controls}\label{app:controls}
\begin{table}[!ht]
\centering\small
\caption{SEPA and retrieval with three emotions. Brackets give pointwise 95\% intervals. Retrieval counts are correct matches out of 40 on CREMA-D. NN chooses a history independently. Assignment optimizes the total cost over bijections. Each rule uses cosine distance (Cos) or squared Euclidean distance (Euc).}
\label{tab:cdretr}
\setlength{\tabcolsep}{4pt}
\begin{tabular*}{\linewidth}{@{\extracolsep{\fill}}lccrrrr@{}}
\toprule
&\multicolumn{2}{c}{SEPA $b$ [95\% interval]} &\multicolumn{2}{c}{NN}&\multicolumn{2}{c}{Assignment}\\
\cmidrule(lr){2-3}\cmidrule(lr){4-5}\cmidrule(lr){6-7}
System & MEAD (8)& CREMA-D (40)& Cos & Euc & Cos & Euc\\\midrule
Recordings & $.801\ [.529,.984]$ & $1.072\ [.959,1.232]$ & 30 &32&34&32\\
PC-Talk Base & $.076\ [-.221,.226]$ & $.039\ [.010,.071]$ &1&0&1&0\\
PC-Talk Self & $.064\ [-.214,.226]$ & $.049\ [.019,.084]$ &1&0&0&0\\
PC-Talk Swap & $.056\ [-.225,.217]$ & $.051\ [.022,.085]$ &0&2&0&1\\
TalkLikeYou Self & $-.162\ [-.603,.137]$ & $.025\ [-.002,.057]$ &1&0&2&4\\
TalkLikeYou Swap & $.265\ [-.047,.537]$ & $-.009\ [-.038,.021]$ &0&0&0&0\\
Xemo-Talker & $.101\ [-.074,.392]$ & $.076\ [-.007,.157]$ &1&3&4&2\\
\bottomrule
\end{tabular*}
\end{table}

\paragraph{History size and matching.}
For the 40 speakers we select one, two or three sentences in each history block. Each selection uses the same sentences for all speakers and emotions. Averaging over all nine, nine and one combinations gives recorded slopes of 1.117, 1.082 and 1.072. The largest configuration means are 0.078, 0.076 and 0.076. Across the 75 recorded speakers, cosine nearest neighbors recover 48 identities and cosine assignment recovers 52. Matching difficulty depends on the number and composition of candidate histories.

\paragraph{Controlled perturbations.}
We perturb centered AU descriptors from the 40 recorded speakers before query averaging. For each noise level we add independent zero-mean Gaussian errors with standard deviation equal to the multiplier times the pooled standard deviation of the centered queries. Each permutation moves all emotions and utterances of one speaker together. Table~\ref{tab:noise} compares flattened query and history means with cosine, concordance correlation (CCC) and MSE. The moment estimates exclude within-query self-products. The across-draw standard deviations of SEPA are 0.015, 0.029 and 0.067 for multipliers 0.5, 1 and 2, respectively. Stability of the mean under independent noise does not imply low variance or robustness to systematic tracking errors.
\begin{table}[!ht]
\centering\small
\caption{Feature-space controls on CREMA-D. Noise and permutation rows average 200 draws. A zero vector has undefined cosine. These controls test the estimator's behavior, without making perceptual claims.}
\label{tab:noise}
\begin{tabular*}{\linewidth}{@{\extracolsep{\fill}}lrrrrrr@{}}
\toprule
Perturbation & Cosine & CCC & Centered MSE & SEPA & $q$ & $L$\\\midrule
Unmodified & .826 & .825 & .0305 & 1.072 & 1.061 & $-.083$\\
Scale 0 & --- & .000 & .0817 & .000 & .000 & 1.000\\
Scale 0.5 & .826 & .684 & .0331 & .536 & .265 & .193\\
Scale 1.5 & .826 & .744 & .0739 & 1.608 & 2.387 & .171\\
Noise $0.5\times$ & .799 & .795 & .0368 & 1.069 & 1.055 & $-.083$\\
Noise $1\times$ & .731 & .719 & .0561 & 1.072 & 1.064 & $-.080$\\
Noise $2\times$ & .571 & .521 & .1321 & 1.077 & 1.083 & $-.071$\\
Permute identities & .002 & .002 & .1734 & .003 & 1.061 & 2.056\\
\bottomrule
\end{tabular*}
\end{table}

\section{A closer look at lip-corner movement}\label{app:lips}
\begin{figure}[!ht]
\centering
\includegraphics[width=.89\textwidth]{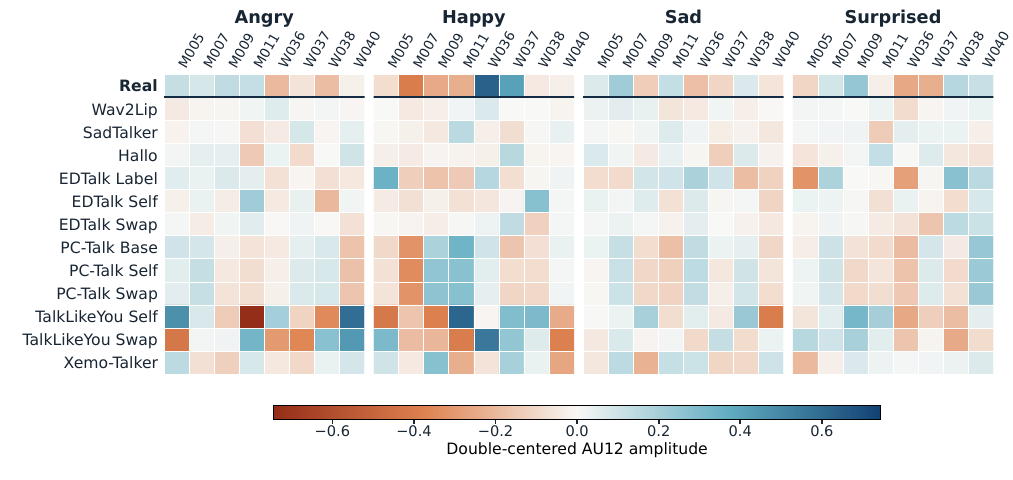}
\caption{AU12 amplitude after removing speaker and emotion main effects. Each cell averages four query clips. Blue indicates greater amplitude than the additive prediction within that condition, and red indicates less. These are relative mouth-corner movements, not classifications of happiness.}
\label{fig:mead-au12}
\end{figure}
For happy speech, M007 and W036 have recorded AU12 deviations of $-0.40$ and $+0.64$, respectively. PC-Talk Self gives $-0.34$ and $+0.06$. Thus one speaker's relative excursion is close to the recorded value while the other's is attenuated. Xemo-Talker gives $-0.05$ and $-0.07$ for these speakers even though the emotion classifier labels every happy query correctly. These illustrative cases were selected after inspecting the results. Appendix~\ref{app:cases} extends the comparison across utterances, speakers and rater judgments. The comparison uses query residuals within each system. The alignment figure in the main text instead compares all six channels against independent historical recordings.

\section{Rater comparisons and scoring}\label{app:raters}
\begin{table}[ht]
\centering
\caption{Majority judgments for reference amplitude (Q1) and
naturalness (Q2). Each entry gives first wins / second wins /
ties / no majority. Within each model, self precedes swap.
The cross-model contrast uses different conditioning inputs.}
\label{tab:expertvotes}
\small
\setlength{\tabcolsep}{3pt}
\begin{tabular}{lcc}
\toprule
Contrast & Q1 & Q2 \\
\midrule
EDTalk & 5/3/17/7 & 5/4/18/5 \\
PC-Talk & 2/1/25/4 & 1/1/29/1 \\
TalkLikeYou & 12/6/8/6 & 11/6/10/5 \\
Xemo vs. PC-self & 15/15/0/2 & 7/19/0/6 \\
\bottomrule
\end{tabular}
\end{table}

\paragraph{Participants and procedure.}
Three researchers in computer science specializing in artificial intelligence took part. None was an author. The study underwent ethics review, and all participants provided informed consent. Participants received USD 50 per hour. We rotated four driver IDs across contrasts and hid system names. Each rater saw 64 of the 128 main trials with the first system on the left. We decoded choices before comparing raters or reversed repeats. A majority required at least two votes for the same candidate or for a tie. For reliability we used all three categories and excluded trials with an abstention. All three raters agreed on 50 of 115 complete amplitude judgments and 36 of 118 complete naturalness judgments. The within-model comparisons contributed 8, 3 and 18 directional amplitude judgments for EDTalk, PC-Talk and TalkLikeYou, respectively.

The clip contribution to $b$ is the inner product of the mean historical interaction and the centered query interaction, divided by $6\widehat S$. Averaging over all 128 queries recovers the estimated system slope. For each directional trial, we assigned one point when the higher score identified the majority choice, half a point for an exact score tie and zero otherwise. Negative AU MSE compares each candidate's six amplitude features directly with those of the displayed reference. The contribution to $b$ uses the historical profile and the centered query panel. These scores therefore draw on different reference information. We computed paired differences within speakers and resampled speakers jointly across scores. The intervals condition on these three raters and the sampled utterances.

\paragraph{Checking the three rounded percentages.}
Three percentages round to 58.6\% at one decimal place. The raters agree on 202 of 345 rater pairs across 115 complete Q1 trials (58.55\%). Among 59 directional trials the contribution to $b$ predicts 34 winners and AU amplitude predicts 35. The two rules agree on 18 correct and eight incorrect predictions, leaving 33 disagreements. Equal weighting of speakers gives 58.5813\% for each rule. The unweighted rates are 57.6\% and 59.3\%.

\begin{table}[t]
\centering
\caption{Agreement with directional Q1 majorities on 59 trials.
We average within speakers, then equally across eight speakers.
Intervals use 5,000 speaker bootstrap draws with raters fixed.
$\Delta$ gives the contribution to $b$ minus each comparator
in percentage points.}
\label{tab:expertmetrics}
\small
\setlength{\tabcolsep}{3pt}
\begin{tabular}{lrr}
\toprule
Score & Match (\%) & $\Delta$ [95\% interval] \\
\midrule
ID cosine & 65.9 & $-7.4$ [$-31.3$, 13.5] \\
SSIM & 64.3 & $-5.7$ [$-29.3$, 16.5] \\
Emotion probability & 58.8 & $-0.2$ [$-25.7$, 23.6] \\
AU amplitude & 58.6 & $0.0$ [$-16.7$, 22.2] \\
Negative AU MSE & 57.3 & $+1.3$ [$-17.4$, 20.2] \\
Contribution to $b$ & 58.6 & --- \\
\bottomrule
\end{tabular}
\end{table}
\paragraph{Agreement and ambiguity.}
On complete trials, pairwise agreement was 58.55\%
for Q1 (Fleiss' $\kappa=0.373$, 115 trials) and 50.0\%
for Q2 ($\kappa=0.233$, 118 trials). Raters repeated their
choices on 16/22 and 16/23 valid reversed trials, respectively.
For Q1, two or more raters selected the same candidate on
59 trials, agreed on a tie on 50, and reached no majority on 19
(Table~\ref{tab:expertvotes}). The cross-model comparison
accounted for 30 of the 59 directional judgments. Of 50 trials
with directional majorities on both questions, 45 favored the
same candidate, including all 24 such within-model trials.
Only three directional Q1 judgments coincided with a Q2 tie,
limiting our ability to isolate amplitude matching from naturalness.

\paragraph{What the choices reveal.}
For Xemo-Talker versus PC-Talk Self, each system won 15 amplitude judgments. PC-Talk Self won 19 naturalness judgments and Xemo-Talker won seven. All five trials on which the two directional majorities diverged occurred in this contrast. Each favored Xemo-Talker for amplitude and PC-Talk Self for naturalness. The judgments can therefore diverge, but the small number of such trials precludes separating these influences reliably.

\paragraph{Sensitivity to aggregation.}
The projection and mean AU range give the same speaker-weighted agreement, yet they predict different winners on 33 of 59 trials. Pooling trials instead yields 34 correct predictions for the projection and 35 for mean range. ID cosine has the highest point estimate, but its paired advantage is uncertain. Even direct AU comparison with the displayed reference reaches only 57.3\%. These results leave open how well the six measured ranges capture what raters attend to in individual performances.
\paragraph{Why the clip comparison has limited scope.}
Let $h$ denote a centered historical vector and $g$ a centered query vector for the same speaker and emotion. For $g=\alpha h$ with $h\ne0$, the contribution $h^\top g/(6\widehat S)$ increases with $\alpha$ for $\widehat S>0$, even beyond one, whereas squared error is minimized at one. The contribution measures directional agreement and can reward overshooting. A future study could first check recognition of independent real profiles using a common avatar to mask appearance, then compare complete generated sets matched in overall amplitude. A reference permutation would test whether judgments follow the target.
\section{Conventional metrics and their interpretation}\label{app:formulas}
Table~\ref{tab:metric-scope} distinguishes the information available to each evaluator. Here we give the formulas used in our experiments. Upper-face deviation and PLAD are conceptual comparisons. The PLAD protocol aggregates at least 500 frames per sequence \citep{tly}. The present benchmark treats short utterances as separate queries. We make no numerical comparison to PLAD.

\subsection{Paired visual fidelity}
We sample at 5 Hz and align each face to a $112\times112$ grid using the two eye centers, nose and mouth corners. Let $x_t,y_t$ denote the recorded and generated color crops at matching indices in the valid set $I$. We require paired coverage of at least 80\% of the longer sequence. Write $\langle\cdot\rangle_I$ for the average over these indices.

\paragraph{Pixel fidelity and structure.}
Let $M=\langle\|x_t-y_t\|_2^2\rangle_I/(3\cdot112^2)$. We report $10\log_{10}(255^2/\max(M,10^{-10}))$ for PSNR. SSIM \citep{ssim} uses channelwise local means, variances and covariance with an $11\times11$ Gaussian window ($\sigma=1.5$), constants $(0.01\cdot255)^2$ and $(0.03\cdot255)^2$, and a five-pixel border exclusion. Both metrics depend on spatial alignment.

\paragraph{Identity similarity.}
Let $h$ denote the unit-normalized SFace \citep{sface} embedding of a crop. We compute
\[
 \mathrm{IDcos}=\langle h(x_t)^\top h(y_t)\rangle_I.
\]
High cosine similarity indicates agreement in facial appearance as represented by the encoder. A nearly static portrait can retain this information.

\paragraph{Lip geometry.}
Let $u_{tj},v_{tj}$ denote the aligned coordinates of outer-lip landmark $j$ in the two crops. We use a fixed normalization in aligned pixels,
\[
 \mathrm{lipNME}=\frac{1}{35.2372}\left\langle
 \frac{1}{20}\sum_{j=1}^{20}\|u_{tj}-v_{tj}\|_2\right\rangle_I .
\]
Smaller values indicate closer mouth shapes at sampled times. This comparison is sensitive to articulation and temporal offsets.

\subsection{Emotion and movement}
\paragraph{Label agreement.}
The classifier trained on FER+ \citep{ferplus} receives $64\times64$ grayscale crops. Let $z_t$ denote the eight logits, $J$ the valid frames of the evaluated clip and $e$ its instructed emotion. We require at least 80\% face coverage. We average probabilities before classification,
\[
 \bar p=|J|^{-1}\sum_{t\in J}\mathrm{softmax}(z_t),\quad
 \mathrm{EmoAcc}=\mathbf 1\{\arg\max_c\bar p_c=e\},\quad
 \mathrm{EmoProb}=\bar p_e.
\]
The classifier can select any of eight classes, including neutral. Neither score requires the target person's prior recordings. The reported accuracy averages clip decisions.

\paragraph{Overall movement.}
For the six filtered AU trajectories in Equation~\ref{eq:amp}, we use
\[
 \mathrm{AUamp}(v)=\tfrac16\sum_j f_j(v),\quad
 \mathrm{AUvel}(v)=\tfrac{25}{6}\sum_j
 \mathrm{median}_t|a_j(t+1)-a_j(t)|.
\]
The first measures range and the second measures typical absolute change per second. Larger values indicate more movement. They do not specify whether the amount suits the speaker. The rater comparison also uses the negative mean squared difference of the six ranges against the displayed reference (Appendix~\ref{app:raters}).

\subsection{Audiovisual synchronization}
We use SyncNet \citep{syncnet} on FaceMesh tracks \citep{mesh} with $224\times224$ crops at 25 Hz and 16 kHz audio. Write $v_t$ and $a_t$ here for visual and audio embeddings at window $t$. For offsets $s\in\{-15,\ldots,15\}$, we compare the visual stream with zero-padded audio embeddings,
\[
 d(s)=\mathrm{mean}_t\|v_t-a_{t+s}\|_2,\quad
 \mathrm{LSE\text{-}D}=\min_s d(s),\quad
 \mathrm{LSE\text{-}C}=\mathrm{median}_s\, d(s)-\min_s d(s).
\]
Lower distance indicates a closer best match. Higher confidence indicates a more distinct minimum. A strong match can occur at a nonzero offset. Both scores depend on tracking and cropping, so comparisons use the same pipeline throughout.
\subsection{Profile agreement and measurement error}
\paragraph{Reliability correction.}
Classical correction for attenuation accounts for measurement error in both variables \citep{attenuation}. In representational similarity analysis, a noise ceiling estimates the agreement attainable given measurement variability \citep{nili}. Here the blocks are utterances. Under the moment assumptions above, $\widehat U/\sqrt{\widehat S\widehat T}$ estimates the angle cosine between two latent interaction profiles. It can exceed one in a finite sample. The slope $b$ also depends on relative magnitude. For example, if $G=R/2$ and $S>0$, the directions agree perfectly but $b=1/2$. \paragraph{Concordance and projection.}
Lin's concordance coefficient \citep{lin} also penalizes scale differences. Its normalization treats the two profiles symmetrically, whereas SEPA uses recorded interaction energy as its reference.

For centered profiles $x,y$ with nonzero joint energy, the empirical concordance is
\[
  \mathrm{CCC}(x,y)=\frac{2\langle x,y\rangle}{\|x\|^2+\|y\|^2}.
\]
For $y=x/2$ and $y=2x$ this gives the same value, $0.8$. The corresponding slopes are $0.5$ and $2$. Distinguishing attenuation from amplification is useful when adjusting expression strength. The empirical CCC in the main text uses observed means, so the split estimates of $b$ and $q$ cannot be substituted directly into this formula.
\clearpage
\begin{figure}[!ht]
\centering
\includegraphics[width=.90\textwidth]{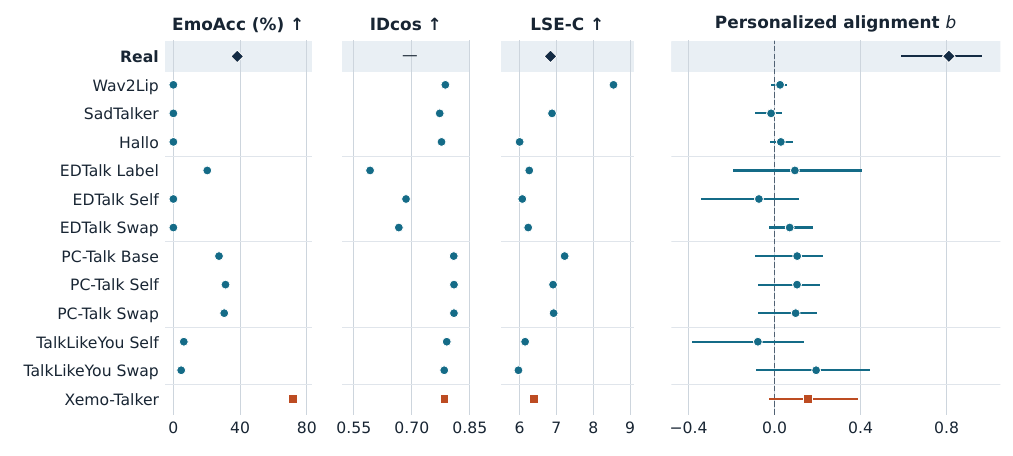}
\caption{MEAD conventional scores and SEPA. Diamonds mark recordings and squares mark Xemo-Talker. Bars show pointwise 95\% intervals. LSE-C uses FaceMesh crops.}
\label{fig:mead-comparison}
\end{figure}

\subsection{Retrieval in the smaller MEAD panel}
MEAD uses four candidates within each identifier group and four emotions (Table~\ref{tab:match}). Recordings recover seven or eight identities and generators at most four. Near zero, squared distance favors small historical norms. All four M-group queries select M005 for Wav2Lip, SadTalker and Hallo. Cosine and one-to-one matching check this failure mode (Appendix~\ref{app:norms}).

\begin{table}[!ht]
\caption{MEAD. Correct history matches out of eight. Euclidean and cosine matching allow repeated choices. Assignment minimizes total squared distance within each group. Uniform guessing gives two expected matches.}
\label{tab:match}
\centering\small\setlength{\tabcolsep}{3.2pt}
\begin{tabular}{@{}lrrr@{}}
\toprule
Condition & Euclidean & Cosine & Assignment\\\midrule
Real&8&7&8\\\midrule
Wav2Lip&3&2&4\\
SadTalker&1&2&1\\
Hallo&2&3&3\\
EDTalk Label&4&2&3\\
EDTalk Self&2&0&1\\
EDTalk Swap&3&4&3\\
PC-Talk Base&0&2&3\\
PC-Talk Self&0&1&3\\
PC-Talk Swap&0&2&3\\
TalkLikeYou Self&2&4&2\\
TalkLikeYou Swap&2&4&3\\
Xemo-Talker&4&4&3\\
\bottomrule\end{tabular}\end{table}
\paragraph{Removing happy speech.}
Omitting each MEAD emotion in turn gives slopes of 0.638--0.903 for recordings and at most 0.277 for generated clips. Without happiness, six recorded speakers still retrieve their own history by squared distance.
%
\clearpage
\section{Case studies of individual expression patterns}\label{app:cases}
These exploratory examples examine the same MEAD panel at four levels, covering a single movement across utterances, a speaker across emotions, a query among competing histories, and a pair of clips judged by raters. We specify the selection rule for each display. All values come from the evaluation panel or the three raters' responses.

\subsection{Consistency of the contrast in Figure~\ref{fig:portraits} across utterances}
Figure~\ref{fig:portraits} shows a deliberately selected example of compression. A raw between-speaker difference for happy speech combines a difference in overall movement with an emotion-specific component. For one AU, subtracting the same emotion mean from both speakers cancels that term. The centered gap is therefore
\[
 \Delta_{\mathrm{centered}}=\Delta_{\mathrm{happy}}-\tfrac14\sum_e\Delta_e,\qquad
 \Delta_e=\bar X_{\mathrm{W036},e}-\bar X_{\mathrm{M007},e}.
\]
Here $\bar X$ denotes the four-query average in each condition. All calculations use unrounded values.
\begin{center}\small
\begin{tabular}{lrrr}\toprule
Condition & Happy gap & Overall gap & Centered gap\\\midrule
Recording & 1.455 & 0.422 & 1.033\\
PC-Talk Base & 1.088 & 0.666 & 0.421\\
PC-Talk Self & 1.229 & 0.831 & 0.399\\
TalkLikeYou Swap & 1.227 & 0.479 & 0.748\\
Xemo-Talker & $-0.002$ & 0.016 & $-0.019$\\\bottomrule
\end{tabular}\end{center}
PC-Talk Self reproduces 84\% of the raw gap but 39\% of the centered gap for this pair. TalkLikeYou Swap retains a larger centered difference despite using another speaker's reference. Audio, portrait geometry and AU estimation may all contribute. These observations cannot separate those effects.

\begin{table}[h]\centering
\caption{Happy speech across all four query IDs. A negative entry indicates that M007 has the larger excursion. The last three columns average unrounded ranges or differences across the four IDs.}
\small\begin{tabular*}{.96\linewidth}{@{}l@{\extracolsep{\fill}}rrrrrrr@{}}\toprule
&\multicolumn{4}{c}{Gap by query ID}&\multicolumn{3}{c}{Mean across queries}\\
\cmidrule(lr){2-5}\cmidrule(l){6-8}
Condition &001&002&007&008&M007&W036&Gap\\\midrule
Recordings & $+1.85$ & $+0.83$ & $+1.36$ & $+1.78$ & 0.58 & 2.04 & $+1.46$ \\
Wav2Lip & $+0.37$ & $+0.57$ & $+0.18$ & $+0.59$ & 0.30 & 0.72 & $+0.43$ \\
SadTalker & $-0.01$ & $-0.03$ & $-0.05$ & $\approx 0$ & 0.35 & 0.33 & $-0.02$ \\
Hallo & $+0.46$ & $+0.26$ & $+0.06$ & $+0.32$ & 0.36 & 0.64 & $+0.28$ \\
EDTalk Label & $+0.30$ & $+0.63$ & $+0.43$ & $+0.74$ & 0.57 & 1.09 & $+0.53$ \\
EDTalk Self & $-0.13$ & $+0.01$ & $-0.13$ & $-0.15$ & 0.31 & 0.21 & $-0.10$ \\
EDTalk Swap & $-0.05$ & $+0.03$ & $+0.03$ & $+0.03$ & 0.36 & 0.37 & $+0.01$ \\
PC-Talk Base & $+1.21$ & $+1.03$ & $+1.00$ & $+1.11$ & 0.38 & 1.47 & $+1.09$ \\
PC-Talk Self & $+1.34$ & $+1.16$ & $+1.11$ & $+1.31$ & 0.39 & 1.61 & $+1.23$ \\
PC-Talk Swap & $+1.29$ & $+1.12$ & $+1.14$ & $+1.22$ & 0.40 & 1.59 & $+1.19$ \\
TalkLikeYou Self & $+0.14$ & $+1.05$ & $+0.45$ & $+0.49$ & 0.28 & 0.81 & $+0.53$ \\
TalkLikeYou Swap & $+0.77$ & $+1.56$ & $+0.97$ & $+1.61$ & 0.27 & 1.50 & $+1.23$ \\
Xemo-Talker & $+0.12$ & $-0.15$ & $+0.07$ & $-0.06$ & 1.03 & 1.03 & $\approx 0$ \\
\bottomrule\end{tabular*}
\end{table}

\paragraph{The direction of the gap.}
W036 has the larger recorded excursion on all four IDs. Xemo-Talker reverses this ordering on 002 and 008. The near equality in the average therefore combines small differences in both directions. PC-Talk Self preserves the ordering on every ID, including 002, where the recorded gap is smallest. PC-Talk Swap also preserves it, so these two speakers alone give little evidence that the reference identity explains the ordering.

\paragraph{A distinction between two tasks.}
A large raw gap in happy speech may reflect a persistent difference between speakers across all emotions. Centering removes that component. The next comparison asks which movements stand out relative to each person's other expressions.
\clearpage
\subsection{Eight speakers across four emotions}
For each speaker we display the AU with the largest sum of squared centered historical amplitudes across emotions. This rule uses history alone. It emphasizes pronounced historical differences and can overstate their typical size. All six AUs enter the main evaluation. The two generated conditions illustrate the contrast between a model receiving an emotion label and one receiving an additional personal reference.

\begin{figure}[h]\centering
\includegraphics[width=.81\linewidth]{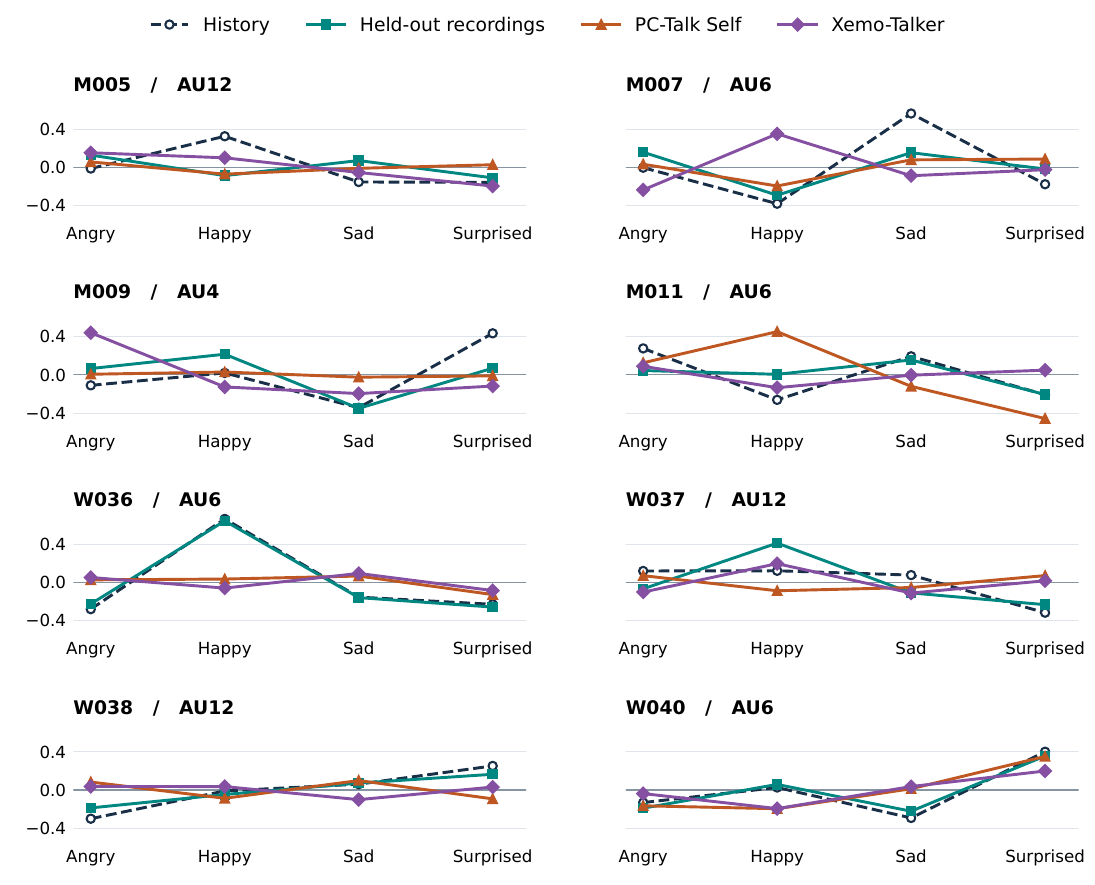}
\caption{Centered AU ranges in the two historical blocks averaged together, held-out recordings and two generated conditions. Each query point averages four utterances. Zero is the additive prediction for that system. The connecting lines guide comparisons across categories and carry no temporal meaning.}
\end{figure}

\paragraph{W036 and M007.}
W036's happy cheek movement (AU6) is unusually large in history ($+0.66$) and in held-out recordings ($+0.64$). PC-Talk Self and Xemo-Talker give $+0.03$ and $-0.06$. For M007 the historical AU6 maximum occurs in sad speech. The held-out maximum is much smaller, while Xemo-Talker places the largest deviation in happy speech.

\paragraph{M009 and M011.}
M009's brow lowering (AU4) remains low in sad speech across the two recorded sets, although the historical peak in surprise weakens. For M011, PC-Talk Self amplifies the contrast between happy and surprised cheek movement, but the happy deviation changes sign relative to history.

\paragraph{M005 and W037.}
M005's historical positive happy deviation reverses in the recorded queries. W037 retains a negative surprise deviation in both recorded sets. These cases show why a historical peak alone is insufficient evidence of recurrence.

\paragraph{W038 and W040.}
W038 has a larger centered lip-corner deviation in surprise than anger in both recorded sets. PC-Talk Self reverses that comparison. For W040 it reproduces the positive surprise deviation closely ($+0.35$ versus $+0.36$), yet misses the negative deviation in sad speech.
\clearpage
\subsection{When conventional scores and movement range disagree}
We fix the query ID at 001 and cycle through the four instructed emotions in speaker order, giving two examples per emotion. Each group compares the same recording with three outputs. We choose one illustrative channel per emotion and hold it fixed across the two speakers. The selected channel captures only part of the expression.

\begin{table}[h]\centering
\caption{Eight matched queries. FER+ gives the predicted class and $P(e)$ is its probability for the instructed class. Range is the raw excursion of the indicated AU. IDcos compares the generated face with the recording. LSE-C uses the FaceMesh crop protocol. Dashes omit self-comparisons.}
\small\setlength{\tabcolsep}{4pt}
\begin{tabular*}{\linewidth}{@{}lll@{\extracolsep{\fill}}llrrrr@{}}
\toprule Speaker & Target & AU & Condition & FER+ & $P(e)$ & Range & IDcos & LSE-C\\\midrule
M005 & angry & AU4 & Recordings & angry & 0.452 & 0.701 & --- & 9.15 \\
 &  &  & Xemo-Talker & angry & 0.718 & 0.383 & 0.790 & 7.87 \\
 &  &  & PC-Talk Self & angry & 0.348 & 0.503 & 0.892 & 8.23 \\
 &  &  & Wav2Lip & neutral & 0.058 & 0.276 & 0.852 & 10.46 \\
\midrule
M007 & happy & AU12 & Recordings & happy & 0.776 & 0.570 & --- & 4.63 \\
 &  &  & Xemo-Talker & happy & 0.981 & 1.192 & 0.834 & 5.43 \\
 &  &  & PC-Talk Self & neutral & 0.193 & 0.394 & 0.843 & 6.19 \\
 &  &  & Wav2Lip & neutral & 0.001 & 0.296 & 0.793 & 7.46 \\
\midrule
M009 & sad & AU15 & Recordings & disgust & 0.050 & 0.290 & --- & 6.36 \\
 &  &  & Xemo-Talker & sad & 0.673 & 0.165 & 0.711 & 6.92 \\
 &  &  & PC-Talk Self & neutral & 0.058 & 0.155 & 0.742 & 6.12 \\
 &  &  & Wav2Lip & neutral & 0.053 & 0.370 & 0.704 & 8.45 \\
\midrule
M011 & surprised & AU1 & Recordings & surprised & 0.704 & 0.872 & --- & 7.07 \\
 &  &  & Xemo-Talker & surprised & 0.958 & 0.248 & 0.760 & 5.28 \\
 &  &  & PC-Talk Self & surprised & 0.748 & 0.566 & 0.833 & 6.06 \\
 &  &  & Wav2Lip & neutral & 0.003 & 0.463 & 0.834 & 8.98 \\
\midrule
W036 & angry & AU4 & Recordings & neutral & 0.150 & 0.518 & --- & 7.38 \\
 &  &  & Xemo-Talker & angry & 0.514 & 0.174 & 0.790 & 6.26 \\
 &  &  & PC-Talk Self & angry & 0.340 & 0.500 & 0.856 & 8.13 \\
 &  &  & Wav2Lip & neutral & 0.006 & 0.497 & 0.832 & 10.27 \\
\midrule
W037 & happy & AU12 & Recordings & happy & 0.897 & 1.966 & --- & 6.40 \\
 &  &  & Xemo-Talker & happy & 0.999 & 1.405 & 0.790 & 6.61 \\
 &  &  & PC-Talk Self & happy & 0.769 & 1.751 & 0.888 & 8.36 \\
 &  &  & Wav2Lip & neutral & 0.001 & 0.169 & 0.840 & 9.31 \\
\midrule
W038 & sad & AU15 & Recordings & neutral & 0.122 & 0.180 & --- & 7.61 \\
 &  &  & Xemo-Talker & neutral & 0.025 & 0.211 & 0.761 & 7.67 \\
 &  &  & PC-Talk Self & neutral & 0.012 & 0.202 & 0.745 & 7.29 \\
 &  &  & Wav2Lip & neutral & 0.005 & 0.159 & 0.745 & 8.06 \\
\midrule
W040 & surprised & AU1 & Recordings & surprised & 0.401 & 0.599 & --- & 6.09 \\
 &  &  & Xemo-Talker & surprised & 0.825 & 0.267 & 0.814 & 6.38 \\
 &  &  & PC-Talk Self & surprised & 0.422 & 0.457 & 0.741 & 4.63 \\
 &  &  & Wav2Lip & neutral & 0.013 & 0.736 & 0.687 & 8.17 \\
\bottomrule\end{tabular*}\end{table}

\paragraph{Anger and brow lowering.}
For M005, both Xemo-Talker and PC-Talk Self receive the angry label, but their AU4 ranges differ. For W036 the recording is classified as neutral. PC-Talk Self and Wav2Lip produce similar brow ranges despite different predicted classes.

\paragraph{Happiness and lip corners.}
Xemo-Talker increases the AU12 range for M007 and decreases it for W037. Both outputs receive high happy probabilities. The classifier thus gives the same direction of evidence for two opposite changes in movement.

\paragraph{Sadness and lip-corner depression.}
For M009, FER+ predicts disgust for the recording and sadness for Xemo-Talker. The generated AU15 range is smaller. For W038, every clip receives a neutral label despite measurable movement.

\paragraph{Surprise and inner brows.}
For M011, Xemo-Talker receives a target probability of 0.958 while its AU1 range is 0.248, compared with 0.872 in the recording. W040 shows the same direction of change.
\clearpage
\subsection{Nearest-neighbor analysis of generated profiles}\label{app:norms}
The Euclidean matching counts in Table~\ref{tab:match} leave open whether errors are scattered across histories or concentrate on one person. We report all eight choices for every condition. Within each identifier group, the closest of four historical profiles is selected independently for each query speaker. This comparison uses the full centered matrix of four emotions and six AUs.

\begin{figure}[h]\centering
\includegraphics[width=.77\linewidth]{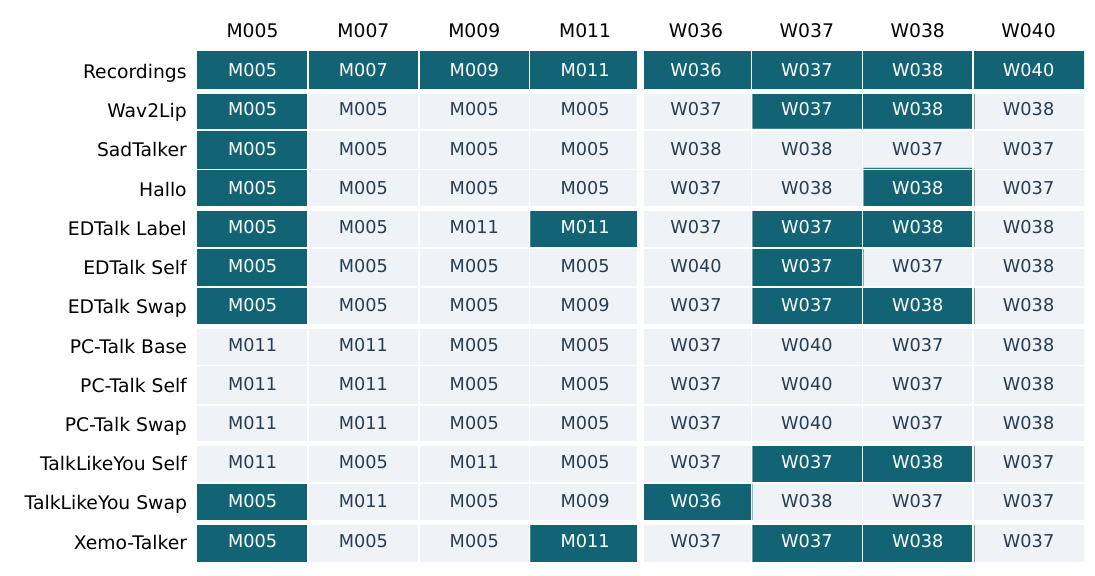}
\caption{Nearest historical profile for every query speaker (columns) and condition (rows). Teal cells denote a correct choice. Gray cells name the closer alternative. Each cell summarizes sixteen query clips. The same historical profile may be selected more than once.}
\end{figure}

\paragraph{Norm sensitivity.}
Flatten each centered $4\times6$ profile to a vector. The historical norms in identifier order are
\begin{center}\small
\begin{tabular}{rrrrrrrr}\toprule
M005&M007&M009&M011&W036&W037&W038&W040\\\midrule
0.601&1.161&0.932&0.890&1.073&0.616&0.659&0.804\\\bottomrule
\end{tabular}\end{center}
For query $g$ and history $h$, the squared distance $\|g\|^2+\|h\|^2-2g^\top h$ approaches $\|h\|^2$ as $g$ vanishes. M-group Wav2Lip norms range from 0.091 to 0.119. Their unanimous selection of M005 yields one correct match even with little separation.

\paragraph{Alternative rules.}
Cosine matching maximizes $g^\top h/(\|g\|\|h\|)$ independently for each query. All norms were positive, though directions can be noisy near zero. Within each group we also minimize $\sum_p\|g_p-h_{\pi(p)}\|^2$ over all bijections $\pi$. Both norm sums are constant across assignments. This removes the advantage of repeatedly choosing one small history but assumes each identity appears once.

\begin{table}[h]\centering
\caption{Squared Euclidean distances divided by 24 to four candidate histories for the second and last speakers in panel order. Bold entries mark the smallest distance in each row.}
\small
\begin{tabular}{llrrrr}\toprule
Query & Condition & M005 & M007 & M009 & M011\\\midrule
M007 & Recording & 0.0947 & \textbf{0.0171} & 0.0903 & 0.0594\\
& PC-Talk Self & 0.0432 & 0.0345 & 0.0455 & \textbf{0.0264}\\
& Xemo-Talker & \textbf{0.0360} & 0.0777 & 0.0505 & 0.0799\\\midrule
Query & Condition & W036 & W037 & W038 & W040\\\midrule
W040 & Recording & 0.0841 & 0.0668 & 0.0492 & \textbf{0.0178}\\
& PC-Talk Self & 0.0720 & 0.0382 & \textbf{0.0164} & 0.0241\\
& Xemo-Talker & 0.0911 & \textbf{0.0264} & 0.0366 & 0.0311\\\bottomrule
\end{tabular}\end{table}

For W040, Xemo-Talker's correct history trails the nearest by 0.0047. For M007 the gap is 0.0417. A binary match count assigns both errors the same weight.
\clearpage
\subsection{When raters distinguish resemblance from naturalness}
Among the 50 trials with directional majorities on both questions, five produced different winners. We include all five, followed by one illustrative trial from each within-model contrast. We chose these three examples after inspecting the judgments. They illustrate how to interpret a vote split and cannot estimate the prevalence of an outcome.

\begin{table}[h]\centering
\caption{Eight rater trials. Counts give first / second / tie after decoding the randomized display order. No rater abstained on these trials. Xemo / PC compares Xemo-Talker with PC-Talk Self. TLY, PC and ED compare Self with Swap for TalkLikeYou, PC-Talk and EDTalk. Both score differences subtract the second candidate from the first.}
\small\setlength{\tabcolsep}{4pt}
\begin{tabular*}{\linewidth}{@{}l@{\extracolsep{\fill}}lllllrr@{}}
\toprule
Speaker & Emotion & ID & Contrast & Amplitude & Naturalness & $\Delta b_{\rm clip}$ & $\Delta(-\mathrm{MSE})$\\\midrule
M007 & sad & 008 & Xemo / PC & 3/0/0 & 0/2/1 & $-0.794$ & $-0.029$ \\
M007 & surprised & 001 & Xemo / PC & 3/0/0 & 1/2/0 & $-0.030$ & $-0.042$ \\
M011 & happy & 001 & Xemo / PC & 2/1/0 & 1/2/0 & $+1.548$ & $+0.215$ \\
W038 & surprised & 002 & Xemo / PC & 2/1/0 & 1/2/0 & $+1.006$ & $+0.002$ \\
W040 & surprised & 007 & Xemo / PC & 3/0/0 & 0/2/1 & $+0.250$ & $-0.205$ \\
\midrule
W040 & surprised & 001 & TLY & 3/0/0 & 3/0/0 & $+0.414$ & $+0.150$ \\
W037 & angry & 007 & PC & 0/2/1 & 0/2/1 & $-0.086$ & $+0.003$ \\
W038 & sad & 008 & ED & 2/0/1 & 1/0/2 & $+0.090$ & $-0.048$ \\
\bottomrule\end{tabular*}
\end{table}

\paragraph{What the two numerical comparisons use.}
The first difference compares the contributions to the alignment slope, using independent histories and the full centered panel. The second compares negative squared errors against the displayed recording, averaged across the six AU ranges. A positive difference favors the first candidate. A clip contribution can exceed one because it is an additive term in a panel average, not a probability.

\paragraph{M007, sad 008 and surprised 001.}
All three raters chose Xemo-Talker for amplitude on both trials, while two chose PC-Talk Self for naturalness on each. Both automatic scores favored PC-Talk Self for amplitude on both trials. Agreement between the two scores therefore offers no guarantee of agreement with a unanimous panel.

\paragraph{M011, happy 001 and W038, surprised 002.}
On each trial, two raters favored Xemo-Talker for amplitude and two favored PC-Talk Self for naturalness. The majority amplitude choice agrees with both automatic scores. For W038, however, the difference in negative MSE is only 0.002. Counting signs gives this small difference the same weight as the larger difference for M011.

\paragraph{W040, surprised 007.}
The three raters agreed on Xemo-Talker for amplitude. Its contribution to alignment was higher, while PC-Talk Self was closer to the displayed reference in raw AU ranges. The two scores compare different aspects of resemblance. A clip can follow the direction of a historical deviation while differing from the absolute amplitude of one performance.

\paragraph{Three within-model contrasts.}
On W040 surprised 001, all three raters favored TalkLikeYou Self on both questions and both scores pointed in the same direction. For W037 angry 007, two favored PC-Talk Swap on both questions and one reported a tie on each. The alignment contribution favored Swap, whereas the reference error slightly favored Self. For W038 sad 008, two raters chose EDTalk Self for amplitude and two judged naturalness similar. This last case is one of only three directional amplitude decisions with a majority naturalness tie.

\paragraph{Scope of these examples.}
All five opposing majorities favored Xemo-Talker for amplitude and PC-Talk Self for naturalness. The other 21 cross-model trials with two directional majorities favored the same candidate on both questions. These observations describe the selected clips and three raters. A direct test of recognition across emotions would require viewers to compare multiple performances of each speaker.
%
\clearpage
\section{Sources of Low Profile Alignment}\label{app:diagnostics}
We revisit the six configurations shared by the two datasets. All comparisons in this section use anger, happiness and sadness. The analyses are exploratory and reuse the original videos. The MEAD panel here excludes surprise, so its slopes differ from those in Table~\ref{tab:mead-main}.

The 40-person generation panel requires 480 queries per condition. It covers PC-Talk and TalkLikeYou with reference exchange, plus Xemo-Talker with direct emotion labels. EDTalk, Hallo, SadTalker and Wav2Lip have no cross-dataset confirmation. The recording order is unverified. Centering removes a constant session offset per speaker but can retain session effects that vary by emotion.

\paragraph{Magnitude and direction.}
When $\widehat S$ and $\widehat T$ are positive, we can express the slope as
\[
 \widehat b=\sqrt{\widehat q}\,\widehat\rho,\qquad
 \widehat\rho=\frac{\widehat U}{\sqrt{\widehat S\widehat T}}.
\]
The first factor compares the magnitudes of repeatable interactions. The second measures directional correspondence using cross-utterance products for both norms. Ordinary cosine uses the lengths of the observed means, which include utterance-specific fluctuations. The cross-product estimator relies on the error assumptions in Appendix~\ref{app:proof}. It becomes unstable as either signal approaches zero.
\begin{center}\begin{minipage}{\linewidth}\makeatletter\def\@captype{table}\makeatother
\caption{Decomposition on the shared emotions. Brackets give pointwise 95\% speaker-bootstrap intervals for $\widehat\rho$. We recompute all moments in each draw. One MEAD TalkLikeYou Swap draw has a nonpositive denominator and is omitted. All other rows use all 2,000 draws.}\label{tab:directions}\centering\small
\begin{tabular*}{\linewidth}{@{\extracolsep{\fill}}lrrrrrrrr@{}}\toprule
&\multicolumn{4}{c}{\textbf{MEAD} (8 speakers)}&\multicolumn{4}{c}{\textbf{CREMA-D} (40 speakers)}\\
\cmidrule(lr){2-5}\cmidrule(l){6-9}
Condition & $\widehat b$ & $\widehat q$ & $\widehat\rho$ & Interval & $\widehat b$ & $\widehat q$ & $\widehat\rho$ & Interval\\\midrule
Recordings & 0.801 & 0.845 & 0.872 & $[0.691, 0.951]$ & 1.072 & 1.061 & 1.041 & $[0.968, 1.117]$ \\
\midrule
PC-Talk Base & 0.076 & 0.273 & 0.146 & $[-0.348, 0.537]$ & 0.039 & 0.076 & 0.141 & $[0.039, 0.237]$ \\
PC-Talk Self & 0.064 & 0.253 & 0.127 & $[-0.372, 0.511]$ & 0.049 & 0.082 & 0.172 & $[0.072, 0.266]$ \\
PC-Talk Swap & 0.056 & 0.259 & 0.110 & $[-0.381, 0.503]$ & 0.051 & 0.077 & 0.181 & $[0.081, 0.277]$ \\
TalkLikeYou Self & $-0.162$ & 0.775 & $-0.184$ & $[-0.523, 0.182]$ & 0.025 & 0.063 & 0.098 & $[-0.007, 0.224]$ \\
TalkLikeYou Swap & 0.265 & 0.512 & 0.370 & $[-0.068, 0.676]$ & $-0.009$ & 0.084 & $-0.030$ & $[-0.125, 0.075]$ \\
Xemo-Talker & 0.101 & 0.630 & 0.128 & $[-0.108, 0.395]$ & 0.076 & 0.252 & 0.151 & $[-0.014, 0.300]$ \\
\bottomrule\end{tabular*}\end{minipage}\end{center}

On CREMA-D, PC-Talk Self has a relative magnitude of $\sqrt{0.082}\simeq0.286$ and a directional estimate of 0.172. Their product gives a slope of 0.049. Xemo-Talker has greater relative magnitude (0.502) and a slightly lower directional estimate (0.151). The intervals overlap substantially. These results give no reliable ranking between the two. For recordings, $\widehat\rho=1.041$ illustrates how noisy cross-products can exceed the population bound. We retain the estimate and its interval.

\paragraph{Profile recovery from a single utterance per emotion.}
We keep both historical blocks fixed and use just one real query per speaker and emotion. Each sentence gives 120 clips. For sentence $j$, we compute $\widehat b_j=\langle (A+B)/2,D_j\rangle/\widehat S$. We then permute the 40 complete query profiles across identities, keeping the three emotions together. This preserves the distribution within each emotion and breaks the identity correspondence.
\begin{center}\begin{minipage}{\linewidth}\makeatletter\def\@captype{table}\makeatother
\caption{Single-sentence recording checks on CREMA-D. The null range contains the central 95\% of 2,000 unrestricted permutation scores. It describes shuffled assignments, not sampling uncertainty in the observed slope.}\label{tab:singlecheck}\centering\small
\begin{tabular*}{\linewidth}{@{\extracolsep{\fill}}lrrr@{}}\toprule
Sentence & Matched $\widehat b_j$ & Shuffled mean & Shuffled range\\\midrule
DFA & 1.068 & $-0.003$ & $[-0.229, 0.219]$ \\
IOM & 1.203 & 0.002 & $[-0.245, 0.244]$ \\
ITS & 0.999 & 0.000 & $[-0.224, 0.213]$ \\
TSI & 1.018 & $-0.005$ & $[-0.251, 0.229]$ \\
\bottomrule\end{tabular*}\end{minipage}\end{center}

Each matched score exceeds all sampled permutations. The four scores share speakers and history, and their average equals the original recording slope by linearity. This checks whether the association depends on a particular sentence. One query cannot estimate cross-query energy. Appendix~\ref{app:intervene} extends this check to the TAI reference and rendered portraits.

\clearpage
\section{Reference changes, facial regions and emotion labels}\label{app:refcheck}
\paragraph{Output sensitivity to reference substitution.}
We compare outputs for the same portrait, utterance and requested emotion. For each pair we take the absolute difference in each of six AU ranges and average over channels and clips. The root mean squared difference uses the same entries. A pair counts as different if any stored range differs at full precision.
\begin{center}\begin{minipage}{\linewidth}\makeatletter\def\@captype{table}\makeatother
\caption{Paired AU differences on three emotions. Self and Swap supply different people as references. Base omits the style video. Each MEAD contrast uses 96 pairs and each CREMA-D contrast uses 480.}\label{tab:refchanges}\centering\small
\begin{tabular*}{\linewidth}{@{\extracolsep{\fill}}llrrr@{}}\toprule
Panel & Contrast & Different pairs & MAE & RMSE\\\midrule
MEAD & PC-Talk Self vs. Swap & 96/96 & 0.0251 & 0.0355 \\
MEAD & PC-Talk Self vs. Base & 96/96 & 0.0664 & 0.1022 \\
MEAD & TalkLikeYou Self vs. Swap & 96/96 & 0.1906 & 0.2939 \\
\midrule
CREMA-D & PC-Talk Self vs. Swap & 480/480 & 0.0169 & 0.0261 \\
CREMA-D & PC-Talk Self vs. Base & 480/480 & 0.0354 & 0.0545 \\
CREMA-D & TalkLikeYou Self vs. Swap & 480/480 & 0.0994 & 0.1665 \\
\bottomrule\end{tabular*}\end{minipage}\end{center}

On CREMA-D, changing the PC-Talk reference identity produces about half the mean absolute difference observed when removing the reference. Changes in stored features establish numerical differences only. Appendix~\ref{app:intervene} compares these changes at the pixel level with a second render of the base condition. These comparisons cannot establish that a model transferred the donor's characteristic pattern.

\paragraph{Robustness to facial region selection.}
TalkLikeYou targets articulation habits \citep{tly}. We therefore recompute the historical signal and slope separately for lip corners (AU12 and AU15), cheek and lip movement (AU6 and AU12), and brows (AU1, AU2 and AU4). The lower 95\% bootstrap endpoints for the three historical signals are 0.031, 0.048 and 0.051. These ranges capture only part of articulation. They do not evaluate phoneme-specific mouth shapes.
\begin{center}\begin{minipage}{\linewidth}\makeatletter\def\@captype{table}\makeatother
\caption{CREMA-D region-specific alignment and emotion separability. Brackets give pointwise 95\% speaker-bootstrap intervals for lip-corner slopes. The final column counts correct assignments in the grouped task below.}\label{tab:regioncheck}\centering\small
\begin{tabular*}{\linewidth}{@{\extracolsep{\fill}}lrrrrr@{}}\toprule
Condition & Lip corners & Interval & Cheek and lip & Brows & Correct / 480\\\midrule
Recordings & 0.995 & $[0.879, 1.125]$ & 0.977 & 1.137 & 326 \\
\midrule
PC-Talk Base & 0.081 & $[0.027, 0.130]$ & 0.049 & 0.032 & 271 \\
PC-Talk Self & 0.111 & $[0.052, 0.165]$ & 0.071 & 0.035 & 304 \\
PC-Talk Swap & 0.120 & $[0.061, 0.175]$ & 0.075 & 0.034 & 299 \\
TalkLikeYou Self & 0.123 & $[0.021, 0.223]$ & 0.074 & $-0.009$ & 265 \\
TalkLikeYou Swap & 0.006 & $[-0.079, 0.085]$ & $-0.005$ & $-0.018$ & 259 \\
Xemo-Talker & 0.067 & $[-0.026, 0.159]$ & 0.059 & 0.075 & 435 \\
\bottomrule\end{tabular*}\end{minipage}\end{center}

For TalkLikeYou Self, the slope rises from 0.025 on all channels to 0.123 at the lip corners. The corresponding recording slope is 0.995. Channel choice changes the size of the discrepancy, while a gap remains even in the region most relevant to articulation.

\paragraph{Emotion recognition and movement separability.}
For each system separately we subtract the mean six-dimensional AU range of each speaker--sentence triplet from its three clips. For a test actor and sentence we exclude both from training. Each emotion centroid averages 39 other actors speaking the three other sentences. We assign each test clip to the closest centroid in Euclidean distance and repeat for all 40 actors and four sentences.

PC-Talk Self yields 304 correct assignments despite only two correct FER+ predictions. The two procedures answer different questions. The grouped task uses all three test performances for centering and learns a separate mapping for each system. Predictions within triplets are dependent. Differences in prosody, timing or rendering could carry label information. The counts measure separability under this design and cannot establish perceived emotion, single-clip accuracy or faithful expression of a particular speaker.
%
\clearpage
\section{Controlled changes to expression strength}\label{app:intervene}
\subsection{Separating an informative reference from its use by a generator}
All controls use the 40 CREMA-D benchmark speakers unless specified. Additional renders are excluded from the 4,416 benchmark videos.
\paragraph{Scoring the reference directly.}
We replace the query mean with the centered $40\times3\times6$ matrix of TAI ranges. We then reassign whole profiles using the fixed cyclic permutation. Both scores use the same history blocks. TAI is disjoint from both history and query sentences. A cohort slope cannot establish reliability for each individual.
\paragraph{From a recording to a scalar command.}
Let $m_{pe}$ be the mean of the six TAI ranges for speaker $p$ and emotion $e$. Let $d$ be its double-centered matrix and $\sigma_d$ its standard deviation across all 120 cells, with divisor 120. For strength multiplier $\lambda$ we set
\[
 \delta_{pe}=\tfrac18\,\mathrm{clip}(d_{pe}/\sigma_d,-2,2),\qquad
 c_{pe}(\lambda)=0.5+\lambda\delta_{pe},\qquad \lambda\in\{0,0.5,1\}.
\]
This rule uses the reference cohort to define a common scale. The evaluator's historical blocks play no part in generating the commands. PC-Talk receives the target emotion and a constant strength $c_{pe}$ throughout each utterance. We retain person index 192, omit the style video and keep the same portrait and audio across settings. We reuse Base and render 480 queries for each of four additional settings (Half, Full, Reassigned and Strong). Strong fixes $c_{pe}=0.75$ for all cells.

\paragraph{A matched distribution of commands.}
Reassigned uses $c_{D(p),e}(1)$, where $D$ is the original cyclic donor permutation. All 40 donors are distinct, with no self-matches. All 120 reassigned commands match the corresponding donor values. This preserves each emotion's input distribution but allows different responses to faces and speech.
\begin{center}\begin{minipage}{\linewidth}\makeatletter\def\@captype{table}\makeatother
\caption{Paired changes on CREMA-D. Each entry gives the first condition minus the second and a pointwise 95\% interval from 2,000 paired speaker resamples. The fitted command schedule and donor mapping stay fixed.}\label{tab:caldiff}
\centering\small
\begin{tabular*}{\linewidth}{@{\extracolsep{\fill}}lrrr@{}}\toprule
Measure & Half $-$ Base & Full $-$ Base & Full $-$ Reassigned\\\midrule
SEPA $b$ & $0.0106\ [0.0009,0.0198]$ & $0.0277\ [0.0057,0.0494]$ & $0.0279\ [0.0036,0.0580]$\\
$q$ & $0.0023\ [-0.0037,0.0084]$ & $0.0153\ [0.0038,0.0260]$ & $0.0017\ [-0.0194,0.0210]$\\
$\widehat\rho$ & $0.0356\ [0.0010,0.0714]$ & $0.0793\ [0.0099,0.1503]$ & $0.0909\ [0.0136,0.1871]$\\
$L$ & $-0.0188\ [-0.0371,0.0011]$ & $-0.0402\ [-0.0788,0.0024]$ & $-0.0541\ [-0.1068,-0.0077]$\\
Cosine & $0.0305\ [0.0013,0.0607]$ & $0.0676\ [0.0094,0.1269]$ & $0.0758\ [0.0116,0.1513]$\\
CCC & $0.0160\ [0.0014,0.0296]$ & $0.0410\ [0.0080,0.0714]$ & $0.0419\ [0.0056,0.0833]$\\
\bottomrule\end{tabular*}\end{minipage}\end{center}
\paragraph{Interpretation.}
For $b$, Full exceeds Half by 0.0172 $[0.0036,0.0306]$. Full versus Reassigned holds the strength distribution fixed and reduces estimated error by 0.0541, consistent with $\Delta L=\Delta q-2\Delta b$. The intervals are exploratory, without adjustment for multiple comparisons. They condition on the observed schedule and donor assignment.

\paragraph{Native style and explicit calibration.}
The native Self-minus-Swap slope contrast is $-0.0013$ $[-0.0051,0.0026]$. Explicit calibration uses the evaluation AU estimator on separate reference clips. Shared detector biases could still favor calibration.
\subsection{Uniform strength on the full panel}
We extended the 0.75 setting from a 12-speaker sensitivity analysis to all 40 speakers, including those 12. This comparison reuses the discovery cohort. Strong raises both the magnitude and directional terms relative to Base. Relative to Full, only the interval for the change in $q$ excludes zero among the six measures below.

\begin{center}\begin{minipage}{\linewidth}\makeatletter\def\@captype{table}\makeatother
\caption{PC-Talk controls on 40 speakers. Paired changes use 2,000 speaker draws. Brackets give pointwise 95\% intervals. Positive differences favor the first condition for alignment, while lower $L$ indicates less error.}\label{tab:uniform}
\centering\small
\begin{tabular*}{\linewidth}{@{\extracolsep{\fill}}lrr rr@{}}\toprule
Measure & Full & Strong & Strong $-$ Base & Full $-$ Strong\\\midrule
SEPA $b$ & .0668 & .0838 & $.0448\ [.0175,.0750]$ & $-.0170\ [-.0450,.0070]$\\
$q$ & .0917 & .1546 & $.0782\ [.0512,.1191]$ & $-.0629\ [-.1031,-.0357]$\\
$\widehat\rho$ & .2206 & .2132 & $.0719\ [.0141,.1232]$ & $.0074\ [-.0557,.0703]$\\
$L$ & .9581 & .9869 & $-.0113\ [-.0583,.0492]$ & $-.0289\ [-.0805,.0146]$\\
Cosine & .1866 & .1813 & $.0623\ [.0129,.1055]$ & $.0053\ [-.0494,.0581]$\\
CCC & .1006 & .1199 & $.0604\ [.0231,.0964]$ & $-.0193\ [-.0553,.0148]$\\
\bottomrule\end{tabular*}\end{minipage}\end{center}
\clearpage
\subsection{Sensitivity to the command and to repeated rendering}
We select 12 positions at indices $\lfloor40i/12\rfloor$ for $i=0,\ldots,11$ in the original actor order. Each setting covers 144 queries. We recompute centering, history energy and the baseline on this subset. Its baseline slope of 0.0041 differs from the full panel's 0.0391. Direct comparisons across these panels would mix a change of speakers with a change of settings.

\begin{center}\begin{minipage}{\linewidth}\makeatletter\def\@captype{table}\makeatother
\caption{Changing one PC-Talk setting at a time. Base uses strength 0.5 and person index 192. Differences use the same 12 speakers in both conditions and pointwise 95\% paired bootstrap intervals.}\label{tab:senspc}
\centering\small
\begin{tabular*}{\linewidth}{@{\extracolsep{\fill}}lrrr@{}}\toprule
Setting & $b$ & $\Delta b$ vs.\ Base & $\Delta q$ vs.\ Base\\\midrule
Repeat Base & .0073 & $.0032\ [-.0060,.0111]$ & $.0010\ [-.0038,.0097]$\\
Strength 0.25 & $-.0027$ & $-.0068\ [-.0633,.0262]$ & $-.0279\ [-.0618,-.0117]$\\
Strength 0.75 & .0577 & $.0536\ [.0218,.1097]$ & $.0584\ [.0236,.1480]$\\
Person index 166 & .0209 & $.0168\ [-.0068,.0611]$ & $-.0009\ [-.0283,.0151]$\\
\bottomrule\end{tabular*}\end{minipage}\end{center}

\paragraph{Pixel differences.}
We decode video at 25 frames per second, resize to $128\times128$ and average absolute RGB differences over channels, pixels and frames, dividing by 255. Each pair has equal frame counts. All 144 Self--Swap pairs differ. The mean absolute difference is 0.00136 for Self versus Swap, 0.00163 for Self versus Base and 0.00143 for Repeat versus Base. The corresponding fractions of nonidentical channel values are 23.87\%, 25.57\% and 24.98\%. Small changes can affect many pixels after compression. A repeat of Base provides context for the size of these differences. Estimating variability under reference conditioning would require repeated Self and Swap renders.

\subsection{Profile retention under 2D motion transfer}
For every query we animate the same neutral portrait twice. The motion comes from either the target or the assigned donor performing the same sentence and emotion. We track facial landmarks at 25 Hz, align each frame by a similarity transform using eye and nose anchors, interpolate missing positions and subtract each landmark's temporal median. We smooth the displacements in time and use a Gaussian kernel to interpolate an inverse warp of the portrait. We encode each $320\times320$ sequence and estimate AU ranges again on the rendered frames.

Own motion gives $b=0.0485$ $[0.0164,0.0976]$ and donor motion gives $0.0274$ $[0.0122,0.0430]$. Their paired difference in $q$ is $0.0414$ $[0.0019,0.0903]$, while the difference in $\widehat\rho$ is $-0.0037$ $[-0.1464,0.1572]$. Both conditions preserve the target portrait. A positive donor slope could reflect dependencies on the portrait or on the detector. The warp cannot reconstruct occluded texture and removes sustained landmark offsets. Its low scores do not provide an upper bound on other rendering methods.

\begin{center}\begin{minipage}{\linewidth}\makeatletter\def\@captype{table}\makeatother
\caption{Replacing complete donor panels with own motion. Values are means over 500 random speaker orders. The standard deviation (SD) measures variation across orders for this fixed cohort. Both endpoints are fixed.}\label{tab:mix}
\centering\small
\begin{tabular*}{\linewidth}{@{\extracolsep{\fill}}lrrrrrr@{}}\toprule
Own panels & $b$ & SD of $b$ & $q$ & $\widehat\rho$ & Cosine & CCC\\\midrule
0/40  & .0274 & .0000 & .0184 & .2020 & .1277 & .0435\\
10/40 & .0327 & .0092 & .0288 & .1942 & .1336 & .0514\\
20/40 & .0378 & .0106 & .0388 & .1920 & .1397 & .0588\\
30/40 & .0438 & .0092 & .0501 & .1954 & .1481 & .0676\\
40/40 & .0485 & .0000 & .0598 & .1982 & .1536 & .0743\\
\bottomrule\end{tabular*}\end{minipage}\end{center}
For each random order we replace the first $k$ speakers' complete sets of 12 donor-driven videos with their own-motion versions and recompute all moments. No feature interpolation is involved. Mean slope, cosine and concordance increase together. These nested mixtures reuse the same endpoints, whose paired slope interval includes zero. The trend is descriptive and cannot establish discrimination between adjacent fractions.
\end{document}